%% file: main.tex
\documentclass{article}

\usepackage{iclr2027_conference,times}
\usepackage{enumitem}
\usepackage{graphicx}
\usepackage{float}
\usepackage{makecell}
\input{math_commands.tex}

\input{preamble.tex}

\newcommand{\revision}[1]{\textcolor{black}{#1}}

\iclrfinalcopy

\begin{document}

\input{frontmatter.tex}

\input{sections/01_introduction.tex}

\input{sections/02_related_work.tex}

\input{sections/03_dataset.tex}
\input{sections/04_model_finetuning.tex}
\input{sections/05_results.tex}
\input{sections/06_conclusion.tex}

\section*{Acknowledgments}
This research is funded by Dien Bien Province under grant number KHCN.09.2026 and by the Vietnam National Foundation for Science and Technology Development (NAFOSTED) under grant number 24/2025/TN. This work also benefited from Hi! PARIS and from State funding managed by the French National Research Agency (ANR) under the France 2030 program, reference ANR-23-IACL-0005.
\input{backmatter.tex}

\clearpage
\appendix
\input{sections/07_appendix.tex}

\end{document}

%% file: math_commands.tex
\usepackage{amsmath,amsfonts,bm}

\def\eqref#1{equation~\ref{#1}}

\def\1{\bm{1}}

\DeclareMathAlphabet{\mathsfit}{\encodingdefault}{\sfdefault}{m}{sl}
\SetMathAlphabet{\mathsfit}{bold}{\encodingdefault}{\sfdefault}{bx}{n}



%% file: preamble.tex
\usepackage{amsmath,amssymb,amsfonts}

\usepackage[utf8]{inputenc}
\usepackage[T5,T1]{fontenc}
\usepackage{vntex}
\usepackage[english]{babel}

\usepackage{graphicx}
\usepackage[table]{xcolor}
\definecolor{drop}{HTML}{C0392B}
\newcommand{\swatch}[1]{\fcolorbox{black!25}{drop!#1}{\rule{0pt}{5pt}\hspace{5pt}}}
\usepackage{textcomp}
\usepackage{booktabs}
\usepackage{threeparttable,tabularx}
\usepackage{multirow}
\usepackage{array}
\usepackage{adjustbox}
\usepackage{float}
\usepackage[section]{placeins}
\usepackage{enumitem}
\usepackage{pifont}
\usepackage{algorithmic}
\usepackage[most]{tcolorbox}
\usepackage{url}
\usepackage{hyperref}
\newtcolorbox{qbox}{
    enhanced,
    colback=white,
    colframe=black,
    boxrule=0.5pt,
    arc=0.8mm,
    left=1.5mm,
    right=1.5mm,
    top=1mm,
    bottom=1mm,
    before skip=1mm,
    after skip=1mm
}

\definecolor{bluebest}{HTML}{DCEAF5}    
\definecolor{bluesecond}{HTML}{EDF4FA}  
\newtcolorbox{abox}{
    enhanced,
    colback=gray!5,
    colframe=black,
    boxrule=0.5pt,
    arc=0.8mm,
    left=1.5mm,
    right=1.5mm,
    top=1mm,
    bottom=1mm,
    before skip=1mm,
    after skip=1mm
}

\newtcolorbox{benchmarkexample}[1]{
    enhanced,
    width=\linewidth,
    colback=white,
    colframe=black,
    boxrule=0.6pt,
    arc=1mm,
    left=3mm,
    right=3mm,
    top=2mm,
    bottom=2mm,
    before skip=2mm,
    after skip=2mm,
    title={#1},
    coltitle=black,
    colbacktitle=white,
    fonttitle=\bfseries,
    attach boxed title to top left={
        xshift=2mm,
        yshift=-1.5mm
    },
    boxed title style={
        colback=white,
        colframe=white,
        boxrule=0pt,
        left=0mm,
        right=0mm,
        top=0mm,
        bottom=0mm
    }
}

\newcommand{\viet}[1]{{\fontencoding{T5}\selectfont #1}}

\def\BibTeX{%
    {\rm B\kern-.05em%
    {\sc i\kern-.025em b}\kern-.08em%
    T\kern-.1667em%
    \lower.7ex\hbox{E}\kern-.125emX}%
}

%% file: frontmatter.tex
\title{Unifying Medical Vision-Language Learning Across Imaging Modalities in Vietnamese: A Multimodal Dataset and Benchmark}

\author{
\makebox[\textwidth][c]{\normalfont Ngoc Trinh Pham$^{1,*}$, Trung Kien Pham$^{1,*}$, The Quan Nguyen$^{1,*}$, Vu Do Dang$^{1}$,} \\
\makebox[\textwidth][c]{Vu Minh Duy Nguyen$^{2}$, Thanh Trung Nguyen$^{3}$, Dac Thai Nguyen$^{1}$,} \\
\makebox[\textwidth][c]{Trung Thanh Nguyen$^{4,1}$, and Phi Le Nguyen$^{1,\dagger}$} \\[0.5ex]
\makebox[\textwidth][c]{$^{1}$AI4LIFE, Hanoi University of Science and Technology, Vietnam} \\
\makebox[\textwidth][c]{$^{2}$Military Hospital 175, Vietnam \hspace{5pt} $^{3}$108 Military Center Hospital, Vietnam} \\
\makebox[\textwidth][c]{$^{4}$Nagoya University, Japan}  \\[0.5ex]
\makebox[\textwidth][c]{$^{*}$Equal contribution. \hspace{5pt} $^{\dagger}$Corresponding author: {lenp@soict.hust.edu.vn}}
}

\maketitle
\begin{abstract}
Medical report generation has advanced rapidly with Vision-Language Models (VLMs), yet progress remains constrained by the scarcity of high-quality paired medical image-report data, particularly for low-resource languages.
Existing datasets are largely modality-specific, covering common modalities such as X-ray, CT, or MRI individually rather than jointly, while PET/CT remains underrepresented.
Moreover, many datasets are assembled from figure screenshots or re-captured images rather than the native DICOM studies acquired in routine clinical practice, limiting their clinical fidelity and practical value.
To address these limitations, we introduce \textbf{ViMed-Rad}, a large-scale multimodal radiology dataset jointly covering four major imaging modalities: X-ray, CT, MRI, and PET/CT.
ViMed-Rad comprises 93,781 clinical studies paired with Vietnamese reports authored by radiologists, including 62,148 X-ray, 13,247 CT, 12,010 MRI, and 6,376 whole-body PET/CT studies.
All studies are native DICOM acquisitions exported from hospital PACS archives, retaining acquisition metadata and spanning diverse anatomical regions and imaging protocols.
Building on ViMed-Rad, we establish \textbf{ViMed-Bench}, a unified benchmark that couples clinical report generation and report-grounded VQA tasks with a multimodal framework integrating modality-specific visual representations into a shared language generation space, so that a single model serves all four modalities.
Benchmarking existing medical VLMs reveals substantial performance gaps across imaging types, particularly for underrepresented modalities, together with a consistent degradation when reports are generated in Vietnamese.
Experiments on ViMed-Rad show that the proposed framework accommodates heterogeneous planar, volumetric, and functional-anatomical imaging within one model, outperforming baselines across all four modalities while retaining most of the accuracy of modality-specific counterparts, and providing a scalable foundation for multi-modality medical VLMs rather than separate models for each imaging domain.
\end{abstract}

%% file: sections/01_introduction.tex
\section{Introduction}
\label{sec:introduction}
Medical imaging plays a central role in diagnosis, treatment planning, and disease monitoring. 
However, shortages of radiologists and increasing imaging demand place substantial pressure on healthcare systems, especially in resource-constrained settings. 
Our survey at major Vietnamese hospitals illustrates this workload, with reported daily volumes per radiologist of approximately 300 X-ray, 45~MRI, 70 CT, and 20 PET/CT examinations. 
These challenges motivate AI-assisted tools that support image interpretation and report drafting under clinical oversight.

Medical Vision-Language Models (VLMs) offer a promising foundation for such tools by connecting medical images with clinical language. 
They support tasks including Visual Question Answering~(VQA) and report generation. 
LLaVA-Med~\cite{li2023llavamed} demonstrates biomedical instruction-following capabilities, while RadFM~\cite{wu2023generalistfoundationmodelradiology} and M3D~\cite{bai2024m3dadvancing3dmedical} extend vision-language learning to 2D and volumetric imaging. 
More recent generalist models, including MedVersa~\cite{zhou2025medversageneralistfoundationmodel} and MedGemma 1.5~\cite{sellergren2026medgemma15technicalreport}, further broaden coverage across imaging modalities and clinical tasks. 
Progress in medical VLMs has been driven by datasets pairing images with clinical text. 
MIMIC-CXR~\cite{PhysioNet-mimic-cxr-2.1.0} provides chest radiographs with radiology reports, and CheXpert Plus~\cite{chambon2024chexpert} adds reports and demographics at a comparable scale.
CT-RATE~\cite{Hamamci_2026} and Merlin~\cite{merlin2026nature} pair chest CT with reports, and MR-RATE~\cite{mrrate2026} and AutoRG-Brain~\cite{lei2024autorgbraingroundedreportgeneration} extend report supervision to MRI.
These resources have enabled substantial methodological progress, but their coverage varies across imaging modalities, clinical settings, languages, and data formats. In clinical practice, patient assessment often requires different imaging modalities depending on diagnostic needs. X-rays provide 2D anatomical views, CT and MRI offer detailed volumetric information for more complex examinations, while PET/CT combines functional and anatomical imaging. Consequently, clinical imaging workflows are inherently heterogeneous, requiring medical AI systems to accommodate diverse imaging types.
In practice, clinicians review several modalities within one Picture Archiving and Communication System (PACS) workflow~\cite{dicomstandard}. 
This motivates the development of unified medical VLMs capable of handling different imaging modalities within a single system, rather than maintaining separate models for each modality. A medical VLM should therefore serve all of them in one system rather than one model per modality.
This requires data spanning the modalities under consistent tasks and protocols, and reflecting the patient population and reporting language of the target setting~\cite{zech2018variable,salme2025lowresource}.
Existing resources satisfy neither requirement fully, leaving two gaps: in modality coverage and access to native imaging, and in geographic and linguistic representation.

\begin{table*}[t]
\vspace{-15pt}
\centering
\caption{Comparison of medical imaging-text datasets across imaging modalities, image format, scale, text supervision, language, and data source. \textbf{2D} and \textbf{3D} denote planar and volumetric imaging; \textbf{EN} and \textbf{VI} denote English and Vietnamese; \textbf{n.r.}\ denotes statistics not reported by the original publication.}
\vspace{3pt}
\label{tab:dataset_comparison}
\renewcommand{\arraystretch}{1.0}
\setlength{\tabcolsep}{2pt}
\scriptsize

\resizebox{\linewidth}{!}{%
\begin{tabular}{l c c c c l r r r l c l}
\toprule
\textbf{Dataset}
& \textbf{X-ray}
& \textbf{CT}
& \textbf{MRI}
& \textbf{PET/CT}
& \textbf{Format}
& \textbf{\# Samples}
& \textbf{\# Patients}
& \textbf{\# Slices}
& \textbf{Text Type}
& \textbf{Lang.}
& \textbf{Source} \\
\midrule

MIMIC-CXR
& 2D & -- & -- & --
& DICOM & 227K & 65K & -- & Report & EN & PhysioNet \\

CT-RATE
& -- & 3D & -- & --
& NIfTI & 25K & 21K & $>$14.3M & Report & EN & CT-RATE \\

RadGenome-Brain MRI
& -- & -- & 3D & --
& NIfTI & 1K & n.r. & n.r. & Report & EN & Public MRI \\

PMC-OA
& 2D & 2D & 2D & 2D
& JPEG & 1,646K & n.r. & -- & Caption & EN & PMC OA \\

OmniMedVQA
& 2D & 2D & 2D & --
& PNG & 118K & n.r. & -- & VQA & EN & Websites \\

M3D-Data
& -- & 3D & -- & --
& Numpy & 120K & n.r. & n.r. & Text \& VQA & EN & Websites \\

MedMD
& 2D & 3D & 3D & --
& Numpy & 16,000K & n.r. & n.r. & Text \& VQA & EN & Websites \\

ViX-Ray
& 2D & -- & -- & --
& PNG & 5.4K & n.r. & -- & Report & VI & Hospital \\

ViMed-PET
& -- & -- & -- & 3D
& DICOM & 2.7K & 2.1K & 1.57M & Report \& VQA & VI & Hospital \\

\midrule

\textbf{ViMed-Rad (Ours)}
& \textbf{2D}
& \textbf{3D}
& \textbf{3D}
& \textbf{3D}
& \textbf{DICOM}
& \textbf{93K}
& \textbf{84K}
& \textbf{28.8M}
& \textbf{Report \& VQA}
& \textbf{VI}
& \textbf{Hospital} \\

\bottomrule
\end{tabular}%
}
\vspace{-11pt}
\end{table*}

\textbf{Fragmented modality coverage and inconsistent access to native imaging.}
Widely used image-report datasets remain concentrated on individual modalities, particularly chest X-ray~\cite{PhysioNet-mimic-cxr-2.1.0,demnerfushman2016preparing,bustos2020padchest} and, increasingly, CT~\cite{Hamamci_2026,chen2024bimcv}.
Resources such as ViMed-PET~\cite{nguyentoward} and PET2Rep~\cite{zhang2025pet2rep} have begun to cover functional imaging, yet supervision remains uneven across X-ray, CT, MRI, and PET/CT.
Native imaging data are also inconsistently available: MIMIC-CXR releases DICOM images~\cite{PhysioNet-mimic-cxr-2.1.0}, whereas other resources distribute publication-derived figures~\cite{lin2023pmcclip,Hu_2024_CVPR} or preprocessed volumes~\cite{Hamamci_2026,bai2024m3dadvancing3dmedical}.
Training and evaluating models on these representations may introduce a gap between benchmark conditions and clinical deployment.
As summarized in Table~\ref{tab:dataset_comparison}, the remaining need is therefore not simply for more images, but for a resource that combines broad modality coverage, native imaging data, and consistent evaluation.

\textbf{Limited geographic and linguistic representation.}
Widely used report-generation datasets draw on a limited set of clinical settings, and large-scale report supervision remains predominantly English~\cite{PhysioNet-mimic-cxr-2.1.0,Hamamci_2026,mrrate2026}. 
Translating existing reports can improve linguistic accessibility, but it does not address differences in patient populations, nor does it reproduce the negation and uncertainty conventions of reports authored in local clinical practice~\cite{salme2025lowresource,wan2023medunic}. 
In Vietnamese, existing resources remain modality-specific: ViX-Ray covers chest X-ray~\cite{nguyen2026vixray} and ViMed-PET covers PET/CT~\cite{nguyentoward}. A broader resource is therefore needed to study both local adaptation and learning across imaging modalities.

To address these gaps, we introduce \textbf{ViMed-Rad}, a large-scale Vietnamese radiology dataset spanning four major imaging modalities: X-ray, CT, MRI, and whole-body PET/CT. ViMed-Rad combines selected public resources with our in-house clinical collection, bringing together 93,781 native-DICOM studies with expert-authored reports and 28.8M slices. 
To the best of our knowledge, it is the first resource to bring these four modalities together in native DICOM format under common task definitions and evaluation protocols.
Building on this resource, we establish \mbox{\textbf{ViMed-Bench}}, a benchmark for report generation and three report-grounded VQA tasks of increasing difficulty.
It includes a unified framework with modality-specific encoders, a shared projector and language model, and progressive training for single- and joint-modality learning.
Using these, we evaluate the model gain from local supervision, and whether one model can serve four modalities without substantial loss relative to modality-specific counterparts.
The main contributions of this work are summarized as follows:
\begin{itemize}[leftmargin=*,topsep=1pt,itemsep=1pt]
    \item We introduce \textbf{ViMed-Rad}, a Vietnamese radiology dataset of 93,781 native DICOM studies with expert-authored reports, covering X-ray (62,148), CT (13,247), MRI (12,010), and whole-body PET/CT (6,376), totaling 28.8M slices. To our knowledge, it is the first to combine these four modalities in native DICOM under common task definitions and evaluation protocols.

    \item We establish \textbf{ViMed-Bench}, which couples report generation and report-grounded VQA tasks of increasing difficulty under fixed patient-level splits. It includes a unified adaptation framework with modality-specific encoders, a shared projector and language model, and progressive fine-tuning for single- and joint-modality learning.

    \item We benchmark medical VLMs alongside GPT-4o and DeepSeek-v4.1 in the same setting, using text generation and radiologist-designed clinical metrics for findings, attributes, negation, and uncertainty.
The evaluation quantifies language gaps, the benefit of local fine-tuning, and the cost of unification: one model retains most clinical accuracy of four modality-specific counterparts.
\end{itemize}

%% file: sections/02_related_work.tex
\section{Related Work}
\textbf{Medical Image-Text Datasets.}
Existing resources differ in the text they pair with an image.
Caption-based datasets~\cite{ruckert2024rocov2,lin2023pmcclip} contain millions of pairs, but figure captions lack the structured findings and diagnostic reasoning found in clinical reports.
Medical VQA datasets~\cite{lau2018dataset,liu2021slake,Hu_2024_CVPR} instead supply targeted questions, which are flat sets of localized pairs with no graded reasoning difficulty.
Report-based resources provide the long-form clinical language required for report generation, with MIMIC-CXR~\cite{PhysioNet-mimic-cxr-2.1.0} for chest X-ray, CT-RATE~\cite{Hamamci_2026} for CT, and MR-RATE~\cite{mrrate2026} for MRI, while BIMCV-R~\cite{chen2024bimcv} relies on GPT-4 translations that may introduce artifacts.
Grounded and functional-imaging resources add spatial and metabolic supervision but remain single-modality, with RadGenome-Chest CT~\cite{Hamamci_2026} grounding chest CT reports in segmented regions, MetaStructAtlas~\cite{zheng2026metastructatlas} grounding whole-body PET/CT findings in organs, PET-Bench~\cite{ye2026unveiling} probing PET perception through hierarchical VQA, and PETWB-REP~\cite{xue2026petwbrep} pairing 490 whole-body PET/CT scans with reports.
Beyond English, ViX-Ray~\cite{nguyen2026vixray} and ViMed-PET~\cite{nguyentoward} cover only Vietnamese chest X-ray and PET/CT.
ViMed-Rad pairs native Vietnamese reports across four modalities with report-grounded VQA tasks ordered by reasoning difficulty.

\noindent \textbf{Medical VLMs and Their Evaluation.} Serving many imaging domains with one model is an active line of work, from RadFM~\cite{wu2023generalistfoundationmodelradiology} and MedVersa~\cite{zhou2025medversageneralistfoundationmodel}, which interleave 2D and 3D inputs, to Uni-Med~\cite{zhu2024unimed}, UniMedVL~\cite{ning2025unimedvl} and Lingshu~\cite{xu2025lingshu}, which unify eight or more modalities.
All train on aggregated public English corpora, so modality, data source and reporting convention vary together and the cost of unification cannot be attributed to any one of them.
Evaluation is equally unsettled: BLEU and ROUGE reward surface wording, motivating content-based metrics such as CheXbert similarity~\cite{smit-etal-2020-combining}, RadGraph-F1~\cite{jain2021radgraph}, RaTEScore~\cite{zhao2024ratescore} and GREEN~\cite{ostmeier2024green}, all built for English chest radiographs and dependent on English schemas, labelers or entity extractors. ViMed-Bench therefore fixes splits and protocol across four modalities and scores findings, locations, attributes, negation and certainty against radiologist-designed schemas.

\begin{table*}[t]
\vspace{-15pt}
\centering
\caption{
Zero-shot performance of medical VLMs on public radiology benchmarks, evaluated against English (EN) references and their Vietnamese (VI) translations.
VI cells are shaded by their relative drop from the EN score of the same model and metric: \swatch{12}~10-25\%, \swatch{24}~25-50\%, \swatch{36}~50-75\% and \swatch{48}~above 75\%, with drops below 10\% left unshaded.
}
\vspace{3pt}
\label{tab:baseline_results}

\renewcommand{\arraystretch}{1.0}
\setlength{\tabcolsep}{2.75pt}
\scriptsize

\resizebox{\linewidth}{!}{%
\begin{tabular}{c|l|l| *{4}{r} *{4}{r} *{4}{r}}
\toprule


&
&
&
\multicolumn{4}{c}{\textbf{IU X-ray}}
&
\multicolumn{4}{c}{\textbf{MIMIC-CXR}}
&
\multicolumn{4}{c}{\textbf{ViX-Ray}}
\\
\cmidrule(lr){4-7}
\cmidrule(lr){8-11}
\cmidrule(lr){12-15}

&
\textbf{Model}
&
\textbf{Lang.}
&
B-4 & R-1 & R-L & BERT
&
B-4 & R-1 & R-L & BERT
&
B-4 & R-1 & R-L & BERT
\\
\midrule

\multirow{8}{*}{%
    \rotatebox[origin=c]{90}{%
        \makecell[c]{\textbf{2D Imaging}}%
    }%
}
& RadFM
& EN
& 4.88 & 36.34 & 27.10 & 76.56
& 1.13 & 15.29 & 11.02 & 64.20
& 0.10 & 6.98 & 6.33 & 59.68
\\
&
& VI
& \cellcolor{drop!48}0.45 & \cellcolor{drop!36}10.01 & \cellcolor{drop!36}9.93 & \cellcolor{drop!12}63.66
& \cellcolor{drop!48}0.12 & \cellcolor{drop!36}4.23 & \cellcolor{drop!36}3.96 & \cellcolor{drop!12}56.13
& 0.22 & 7.43 & 7.07 & 59.84
\\

& LLaVA-Med
& EN
& 0.29 & 5.88 & 3.93 & 63.39
& 0.63 & 18.32 & 10.55 & 66.22
& 0.60 & 17.31 & 11.05 & 66.81
\\
&
& VI
& \cellcolor{drop!12}0.26 & 5.44 & 5.16 & 59.39
& \cellcolor{drop!36}0.31 & \cellcolor{drop!36}6.85 & \cellcolor{drop!24}5.56 & 59.62
& \cellcolor{drop!24}0.40 & \cellcolor{drop!24}9.61 & \cellcolor{drop!12}8.36 & \cellcolor{drop!12}59.72
\\

& MedVersa
& EN
& 5.34 & 40.30 & 28.57 & 77.50
& 3.72 & 31.45 & 20.72 & 73.06
& 0.90 & 19.59 & 13.64 & 70.19
\\
&
& VI
& \cellcolor{drop!48}0.48 & \cellcolor{drop!36}11.20 & \cellcolor{drop!36}11.01 & \cellcolor{drop!12}64.26
& \cellcolor{drop!48}0.24 & \cellcolor{drop!48}6.82 & \cellcolor{drop!36}6.46 & \cellcolor{drop!12}61.42
& \cellcolor{drop!36}0.36 & \cellcolor{drop!36}8.10 & \cellcolor{drop!24}7.84 & \cellcolor{drop!12}60.72
\\

& MedGemma~1.5
& EN
& 4.89 & 35.60 & 26.62 & 75.74
& 2.69 & 27.80 & 18.03 & 70.14
& 0.51 & 15.94 & 9.47 & 66.86
\\
&
& VI
& \cellcolor{drop!48}0.46 & \cellcolor{drop!36}10.85 & \cellcolor{drop!36}10.45 & \cellcolor{drop!12}63.63
& \cellcolor{drop!36}0.82 & \cellcolor{drop!36}13.33 & \cellcolor{drop!36}8.88 & 63.32
& \cellcolor{drop!12}0.43 & 15.57 & 10.12 & 65.81
\\

\midrule


&
&
&
\multicolumn{4}{c}{\textbf{CT-RATE (CT)}}
&
\multicolumn{4}{c}{\textbf{BIMCV-R (CT)}}
&
\multicolumn{4}{c}{\textbf{MR-RATE (MRI)}}
\\
\cmidrule(lr){4-7}
\cmidrule(lr){8-11}
\cmidrule(lr){12-15}

&
\textbf{Model}
&
\textbf{Lang.}
&
B-4 & R-1 & R-L & BERT
&
B-4 & R-1 & R-L & BERT
&
B-4 & R-1 & R-L & BERT
\\
\midrule

\multirow{8}{*}{%
    \rotatebox[origin=c]{90}{%
        \makecell[c]{\textbf{3D Volumetric}}%
    }%
}
& RadFM
& EN
& 1.33 & 23.10 & 19.14 & 64.43
& 0.13 & 11.95 & 9.02 & 57.56
& 0.10 & 9.33 & 6.15 & 62.07
\\
&
& VI
& \cellcolor{drop!48}0.02 & \cellcolor{drop!48}2.50 & \cellcolor{drop!48}2.44 & \cellcolor{drop!12}54.87
& \cellcolor{drop!36}0.04 & \cellcolor{drop!12}9.99 & \cellcolor{drop!12}7.47 & 56.90
& \cellcolor{drop!36}0.04 & \cellcolor{drop!48}1.44 & \cellcolor{drop!48}1.27 & \cellcolor{drop!12}55.72
\\

& LLaVA-Med
& EN
& 1.06 & 20.45 & 12.44 & 67.10
& 0.35 & 15.13 & 9.00 & 62.73
& 0.06 & 12.45 & 9.19 & 63.81
\\
&
& VI
& \cellcolor{drop!24}0.60 & \cellcolor{drop!36}8.38 & \cellcolor{drop!36}4.23 & 61.10
& \cellcolor{drop!24}0.23 & \cellcolor{drop!24}8.92 & \cellcolor{drop!24}4.72 & 59.90
& \cellcolor{drop!48}0.01 & \cellcolor{drop!48}1.70 & \cellcolor{drop!48}1.30 & 58.41
\\

& M3D
& EN
& 1.52 & 26.02 & 12.47 & 70.09
& 0.14 & 17.95 & 8.91 & 66.78
& 1.36 & 19.57 & 13.08 & 68.53
\\
&
& VI
& \cellcolor{drop!48}0.11 & \cellcolor{drop!48}3.42 & \cellcolor{drop!36}3.42 & \cellcolor{drop!12}53.55
& \cellcolor{drop!12}0.11 & \cellcolor{drop!24}12.45 & \cellcolor{drop!24}5.40 & 65.47
& \cellcolor{drop!48}0.21 & \cellcolor{drop!48}1.57 & \cellcolor{drop!36}4.82 & 61.84
\\

& MedVersa
& EN
& 0.11 & 15.85 & 10.56 & 66.61
& 0.06 & 0.64 & 0.54 & 49.71
& 0.01 & 4.51 & 3.88 & 58.81
\\
&
& VI
& \cellcolor{drop!48}0.01 & \cellcolor{drop!48}0.60 & \cellcolor{drop!48}0.49 & \cellcolor{drop!12}56.75
& \cellcolor{drop!12}0.05 & \cellcolor{drop!24}0.42 & \cellcolor{drop!12}0.43 & 48.32
& 0.01 & \cellcolor{drop!48}0.13 & \cellcolor{drop!48}0.13 & \cellcolor{drop!12}52.53
\\

\bottomrule
\end{tabular}%
}
\begin{minipage}{\textwidth}
\footnotesize \centering
\vspace{3pt}
{{B-4}, {R-1}, {R-L} and {BERT} denote BLEU-4, ROUGE-1, ROUGE-L and BERTScore, {and higher is better}.}
\end{minipage}
\vspace{-10pt}
\end{table*}

\noindent \textbf{Cross-Lingual Medical Report Generation.}
The cross-lingual behaviour of medical VLMs has received far less attention than their English performance.
Med-UniC~\cite{wan2023medunic} shows that language communities introduce a measurable bias into medical vision-language pretraining that degrades multimodal and vision-only tasks alike, and adapting a VLM to the target language outperforms general and domain-only baselines in European languages~\cite{salme2025lowresource}.
Whether these observations extend to a low-resource language and to volumetric and functional imaging remains untested.
We therefore evaluate five medical VLMs, RadFM~\cite{wu2023generalistfoundationmodelradiology}, LLaVA-Med~\cite{li2023llavamed}, M3D~\cite{bai2024m3dadvancing3dmedical}, MedVersa~\cite{zhou2025medversageneralistfoundationmodel}, and MedGemma~1.5~\cite{sellergren2026medgemma15technicalreport}, on public X-ray, CT, and MRI benchmarks against English references and their Vietnamese translations.
As shown in Table~\ref{tab:baseline_results}, most models degrade in Vietnamese, most sharply in BLEU and ROUGE, although the magnitude varies across models and modalities.
Generating in English and translating the output into Vietnamese scores higher than generating in Vietnamese directly for most models and benchmarks (Table~\ref{tab:baseline_deepseek_combined}).
Current medical VLMs are therefore weak cross-lingual report generators, which motivates the native Vietnamese supervision provided by the proposed ViMed-Rad.

%% file: sections/03_dataset.tex
\section{ViMed-Rad: A Vietnamese Multimodal Medical Image-Report Dataset}

\subsection{The Proposed Dataset}
\noindent \textbf{Dataset Overview.} ViMed-Rad pairs 93,781 radiology studies with free-text reports authored by the radiologist who signed the examination, covering X-ray, CT, MRI, and PET/CT from two hospitals (Table~\ref{tab:multimodal_dataset_statistics}).
Three properties distinguish it from existing report resources.
First, every study is native DICOM exported from the hospital archive with its acquisition metadata intact, rather than a screenshot, a re-captured figure, or a re-encoded image, which preserves the intensity scales, geometry, and sequence information that volumetric encoders depend on.
Second, images and reports are linked through the request identifier shared by the radiology information and archiving systems, never by patient and date, so a report cannot be attached to a different examination of the same patient.
Third, X-ray, CT, and MRI are drawn from the same institution and reporting convention, so comparisons among these three modalities isolate the effect of modality rather than of data source or writing style; PET/CT is contributed by a second national referral hospital, integrating the ViMed-PET collection~\cite{nguyentoward}, under a comparable but distinct reporting convention.
The resulting resource contains 28.8M slices across diverse anatomical regions and acquisition protocols, and is used under the applicable ethical and data-protection requirements, with ethical approval and consent in place.

\begin{table*}[t]
\vspace{-15pt}
\centering
\caption{
Demographic and imaging statistics of the proposed ViMed-Rad
multimodal dataset. X-ray, CT, and MRI data are collected in 2025,
while PET/CT data span 2017-2025, excluding 2022.
\textbf{Demo.} denotes demographics,
and SD denotes standard deviation.
Dashes (--) indicate statistics that do not apply to the modality.
}
\small
\vspace{3pt}
\label{tab:multimodal_dataset_statistics}
\setlength{\tabcolsep}{3.5pt}
\small

\begin{tabular}{c|p{3.0cm}|c c c c}
\toprule
& \textbf{Statistic}
& \textbf{X-ray}
& \textbf{CT}
& \textbf{MRI}
& \textbf{PET/CT} \\
\midrule

& Studies
& 62,148
& 13,247
& 12,010
& 6,376 \\

& Patients
& 54,077
& 11,830
& 11,410
& 6,309 \\

\midrule

\multirow{4}{*}{\rotatebox{90}{\textbf{Demo.}}}
& Age (mean $\pm$ SD)
& $46.21 \pm 16.97^{\dagger}$
& $52.87 \pm 16.51$
& $50.36 \pm 15.95$
& $59.08 \pm 14.63$ \\

& Age (range)
& $0$-$120^{*}$
& $5$-$99$
& $6$-$98$
& $2$-$96$ \\

& Male
& 27,043 (50.01\%)
& 6,658 (56.28\%)
& 5,917 (51.86\%)
& 4,153 (65.81\%) \\

& Female
& 27,034 (49.99\%)
& 5,172 (43.72\%)
& 5,493 (48.14\%)
& 2,156 (34.19\%) \\

\midrule

\multirow{3}{*}{\rotatebox{90}{\textbf{Imaging}}}
& Images / volumes
& $1.44 \pm 0.84$
& $5.18 \pm 2.56$
& $12.95 \pm 7.58$
& $2.00 \pm 0.00$ \\

& Total slices
& --
& 19,594,389
& 5,593,842
& 3,579,984 \\

& Slices / volume
& --
& $285.71 \pm 223.87$
& $35.96 \pm 48.72$
& $280.33 \pm 42.36$ \\

\bottomrule
\end{tabular}
\begin{minipage}{\textwidth}
\vspace{3pt}
\footnotesize \centering
$^{*}$Age 0 indicates patients younger than one year.\\
$^{\dagger}$X-ray age statistics are computed over the 50,701 patients (of 54,077) with an available age.
\end{minipage}
\vspace{-10pt}
\end{table*}

\begin{figure}[t]
\centering
\vspace{-5pt}
\includegraphics[
  width=\linewidth
]{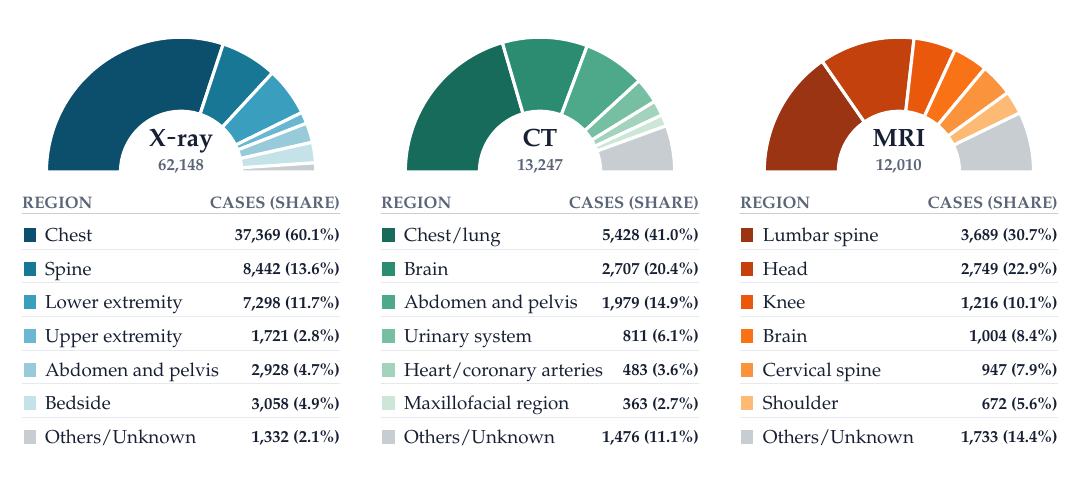}
\vspace{-25pt}
\caption{Distribution of examinations by anatomical region across modalities. The six most frequent regions are shown. PET/CT is excluded as all examinations are whole-body.
}
\label{fig:body_part_distribution}
\vspace{-10pt}
\end{figure}

\noindent \textbf{Anatomical and Protocol Diversity.}
The dataset covers diverse anatomical regions and acquisition protocols
across modalities. For X-ray and CT, anatomical regions are determined from
the examination protocol, while MRI regions are assigned at the patient
level by majority voting over \texttt{BodyPartExamined} across series. Figure~\ref{fig:body_part_distribution}
shows the six most frequent regions for each modality, with the remainder
grouped as Others. X-ray is dominated by chest examinations, CT by
chest/lung and brain, and MRI by lumbar spine and head. PET/CT is not
included because all examinations are whole-body.

\noindent \textbf{Report Characteristics.}
Reporting styles differ across modalities.
Chest X-ray reports are short and templated (median 48 tokens), with findings in 24.1\% of studies, normal impressions in 53.1\%, and 71.2\% containing recurring text.
CT and MRI reports are longer (282 and 392 tokens) and typically separate findings from conclusions.
Negation appears in 68.3\%, 97.0\%, and 82.1\% of X-ray, CT, and MRI reports, while explicit uncertainty occurs in 26.8\% of CT and 25.3\% of MRI reports.
PET/CT reports follow a region-based structure and describe individual lesions with uptake measurements.


\noindent \textbf{Data Pre-processing.}
Reports are standardized, parsed into findings and conclusions, and de-identified.
X-ray DICOM images are converted to 8-bit grayscale using their intensity metadata.
CT slices are grouped into series, filtered for non-diagnostic series, and reconstructed into 3D NIfTI volumes with \texttt{dicom2nifti}.
MRI series are reconstructed, mapped to T1, T2, FLAIR or T1c, resampled to $1\text{mm}^3$, skull-stripped with HD-BET~\cite{Isensee2019} and split into $128^3$ patches, with missing sequences zero-filled and flagged by an availability mask.
PET/CT follows the protocol of \citet{nguyentoward}, partitioning whole-body volumes into head-neck, chest and abdomen-pelvis.
Appendix gives the full statistics and processing details.

\subsection{Benchmark Tasks}

ViMed-Bench defines four tasks over ViMed-Rad, report generation and three report-grounded VQA tasks, together with a cross-lingual alignment set built from public data.
Every modality is split at the patient level, and images from one study stay grouped and share a single reference report, so no study is divided across splits.
Appendix gives the per-modality counts for every task and split.

\paragraph{Counting units.}
A patient denotes a distinct individual, whereas a study denotes one imaging examination linked to its source report. A study may contain multiple radiographs, series, or reconstructed volumes.
PET/CT contributes region-level image-report pairs. 
A VQA example denotes one question-answer pair. 
We report these units separately.

\noindent \textbf{Report Generation.}
The primary task pairs each study with its signed report, giving 54,608 studies across the four modalities.
PET/CT reports are dictated region by region, so each whole-body scan and its report are divided into head and neck, chest, and abdomen and pelvis pairs, which keeps every target report within the span the radiologist actually described.

\noindent \textbf{Report-grounded VQA.}
Report generation alone confounds visual understanding with fluency in long clinical prose, so three question-answering tasks probe the same content in shorter form.
Questions are generated from the imaging indication, radiological description, and diagnostic conclusion of the paired report, and must preserve its negation and uncertainty, so a model cannot score well by ignoring hedged or denied findings.
The tasks differ in how much scaffolding they leave the model:
\begin{itemize}[leftmargin=*,topsep=2pt,itemsep=1pt,parsep=0pt]
  \item \textbf{VQA-Select} (25,341 studies) asks modality-aware multiple-choice questions on acquisition, anatomy, and abnormal findings, with four randomly ordered candidates.
  \item \textbf{VQA-Respond} (23,876 studies) removes the candidates and requires a concise open-ended answer.
  \item \textbf{VQA-Compose} (20,290 studies) draws on structured findings extracted from the reference report, so one question can combine anatomy, presence, location, size, morphology, and certainty; each item carries a difficulty level from 1 to 4.
\end{itemize}

\noindent \textbf{Cross-lingual Alignment.}
To test whether public English supervision transfers, we translate MIMIC-CXR~\cite{PhysioNet-mimic-cxr-2.1.0} and CT-RATE~\cite{Hamamci_2026} reports into Vietnamese while preserving the original image-report pairing, giving 41,077 X-ray and 10,636 CT studies.
The set supports contrastive alignment and report generation for the two modalities with comparable public resources, and MRI and PET/CT are excluded for lack of an equivalent.

%% file: sections/04_model_finetuning.tex
\section{ViMed-Bench: Benchmark for Vietnamese Multimodal Medical Vision-Language Learning}
\label{sec:model}
\label{sec:fine_tuning}

\begin{figure*}[t]
    \centering
    \includegraphics[width=\linewidth]{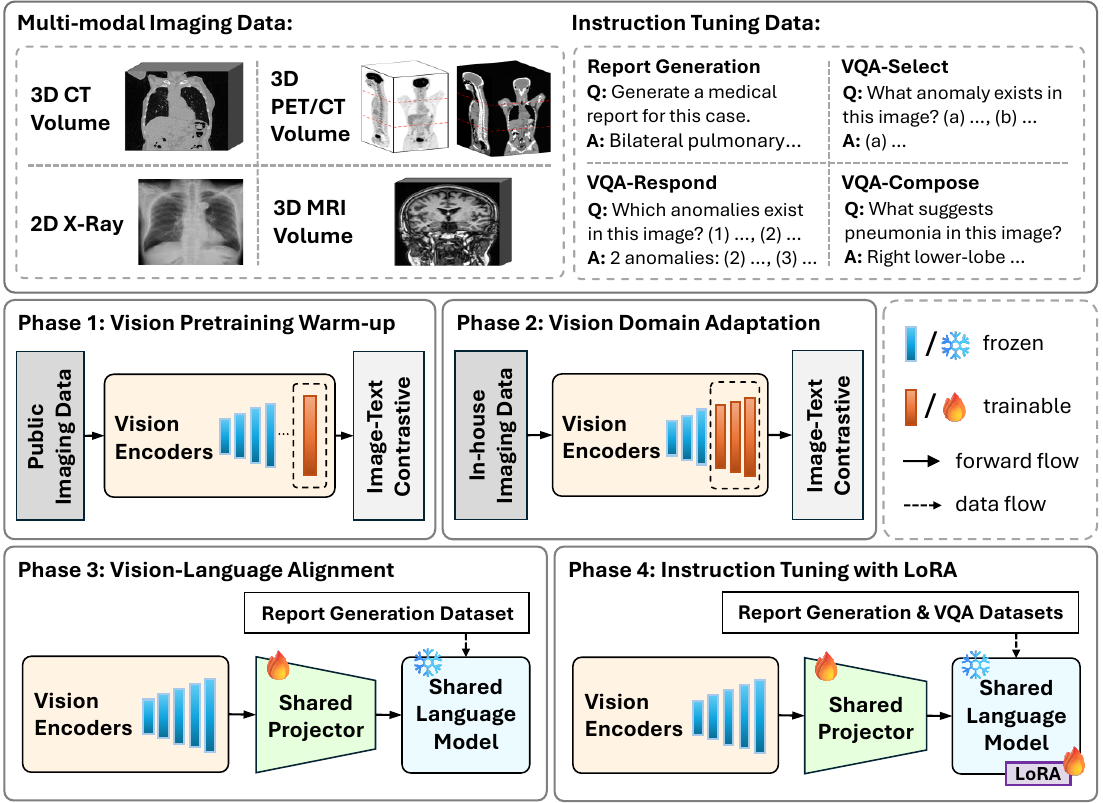}
    \caption{{\textbf{Overview of the proposed ViMed-Bench.}
    \textbf{Top:} four imaging modalities paired with report generation and report-grounded VQA tasks.
    \textbf{Bottom:} the four training phases from contrastive encoder adaptation to instruction tuning with Low-Rank Adaptation (LoRA).}}
    \label{fig:finetuning_pipeline}
    \vspace{-10pt}
\end{figure*}

\noindent \textbf{Unified Architecture.}
A single shared encoder is ruled out by the differences in dimensionality and structure across X-ray, CT, MRI, and PET/CT, while a separate model for each modality forfeits the clinical language they have in common.
We therefore keep the encoder modality-specific and share everything above it, so that one decoder and one set of task instructions serve all four modalities.
For X-ray, we use MedSigLIP from MedGemma~\cite{sellergren2026medgemma15technicalreport}, a medical image-text pretrained SigLIP encoder.
For CT we use the ViT-3D of M3D~\cite{bai2024m3dadvancing3dmedical}, which models volumetric context, and for MRI we use M2FTrans~\cite{10288381}, which fuses the T1, T2, FLAIR, and T1c sequences and tolerates missing ones.
For PET/CT we adopt CT-ViT~\cite{Hamamci_2026}, initialized from the checkpoint released by \citet{nguyentoward}, to encode tracer uptake alongside anatomy.
All four feed a shared projector and Qwen3-4B-Instruct-2507~\cite{qwen3technicalreport}.

\noindent \textbf{Progressive Fine-tuning}
The four modalities differ by an order of magnitude in available studies, so training the encoders and the language model end-to-end would let the largest dominate the gradient, while full updates would erase the pretrained visual knowledge the smallest ones rely on.
We therefore adapt the components in four phases (Figure~\ref{fig:finetuning_pipeline}), unfreezing at each phase only what that phase requires.
In both contrastive phases we draw study-disjoint batches with at most one image-report pair per study, so two views sharing a report are never treated as negatives.

\begin{itemize}[leftmargin=*,topsep=2pt,itemsep=2pt,parsep=0pt]
\item \textbf{Phase 1: Vision Pretraining Warm-up.}
Encoders pretrained on English clinical text may be weakly aligned with
Vietnamese despite strong medical representations, so we run a lightweight
contrastive warm-up on the Cross-Lingual Alignment set. We update only the
last layer of each X-ray and CT encoder while keeping MRI and PET encoders
frozen, as no comparable public data are available.
\item \textbf{Phase 2: Visual Domain Adaptation.}
Phase~1 leaves the visual distribution shift to in-house clinical data unaddressed, so we adapt the encoders contrastively on the Report Generation training split, using paired images and reports without task supervision.
We unfreeze the last three to four layers of all four encoders, adapting each modality to the local acquisition distribution while retaining the pretrained features below.
\item \textbf{Phase 3: Vision-Language Alignment.}
Modality-specific adapters project the four frozen encoders into a shared
1024-dimensional space, followed by a Perceiver resampler that compresses
them into 128 visual tokens and a projector that maps them into the language
model space with learned modality embeddings and tags. We freeze the encoders
and language model, training only adapters, resampler, projector, and tag
embeddings on Report Generation data.
\item \textbf{Phase 4: Instruction Tuning with LoRA.}
We apply Low-Rank Adaptation (LoRA)~\cite{hu2022lora} to every attention and
MLP projection layer of the language model and optimize them jointly with the
visual interface, at a lower learning rate for the latter, across Report
Generation and three VQA tasks.
X-ray contributes roughly twelve times as many report-generation studies as MRI,
so we apply sampling quotas over modalities and tasks to keep any one from
dominating.

\end{itemize}

\noindent \textbf{Evaluation Metrics.}
We score reports on two axes.
Text-level agreement uses BLEU-4 (B-4), ROUGE-1 (R-1), ROUGE-L (R-L), and BERTScore (BERT), covering $n$-gram precision, lexical overlap, sequence-level similarity, and contextual semantic similarity.
These reward wording rather than clinical content, so we score each modality against the radiologist-designed finding schema of Appendix, extracting findings and their attributes from the reference and the prediction independently and reporting macro-averaged Precision (P), Recall (R), and F1 over the finding labels. 
We additionally report GREEN~\cite{ostmeier2024green}; since it is an English-only metric and our models generate Vietnamese reports, we translate each reference and prediction independently into English before scoring (translated GREEN, Appendix~\ref{app:green}).

%% file: sections/05_results.tex
\section{Experiments}
\textbf{Model Variants.} We develop three variants to study modality specialization, multimodal joint learning, and supervision scaling.
\textbf{Single} trains a separate model for each modality on ViMed-Rad alone.
\textbf{Joint-I} trains one unified model across all four ViMed-Rad modalities, isolating the effect of joint multimodal learning.
\textbf{Joint-F} adds the Cross-Lingual Alignment set to evaluate the impact of larger and more diverse supervision.
Together, these variants examine whether supervised adaptation improves Vietnamese report generation, whether joint training can match modality-specific models, and how data scaling affects generalization.
All experimental settings are provided in the Appendix.

\textbf{Comparison with Existing Medical VLMs.} We compare the three variants with existing medical VLMs and GPT-4o on the proposed ViMed-Rad test set (Table~\ref{tab:inhouse_all}).
Existing models are evaluated in a few-shot setting, while the proposed variants are fine-tuned on Vietnamese clinical reports.
All proposed models consistently outperform prior VLMs across four modalities, demonstrating the value of supervised adaptation for low-resource report generation.
Compared with GPT-4o, the best variants achieve 1.42$\times$, 1.28$\times$, 1.17$\times$, and 1.12$\times$ higher BERTScore on X-ray, CT, MRI, and PET/CT, respectively.
On CT, Joint-F further achieves 24.50$\times$ higher BLEU-4 and 2.38$\times$ higher ROUGE-L, showing improved semantic alignment and report structure generation. 
These comparisons aim to quantify the limitations of existing VLMs in Vietnamese report generation without local fine-tuning and motivate native clinical supervision, rather than establish architectural superiority.

\textbf{Effect of Joint Multimodal Training and Supervision Scaling.} We next analyze the contribution of different training strategies.
Single achieves strong modality-specific performance but requires maintaining separate models.
Joint-I provides a competitive unified alternative, achieving comparable semantic quality while learning from all modalities jointly.
Scaling from Joint-I to Joint-F further improves generation performance on several modalities when additional public supervision is introduced.
On X-ray, Joint-F improves BLEU-4 from 10.64 to 16.62 (+56.2\%), while CT BLEU-4 increases from 42.11 to 46.06 (+9.4\%).
Under an identical training recipe (Table~\ref{tab:joint_pairs}), joint training matches single-modality performance on X-ray ($\Delta$GREEN +0.1 and +1.6) and improves CT GREEN by 11.8 to 12.5 points. Clinical F1 gains from Joint-I to Joint-F vary across modalities: +1.71 (X-ray), +0.95 (CT), +0.03 (MRI), and $-1.36$ (PET/CT), potentially reflecting imbalanced public supervision (36K, 7.6K, 800, and no additional reports, respectively; Table A8).

\begin{table*}[t]
\vspace{-15pt}
  \centering
  \caption{Report generation and clinical evaluation on the proposed ViMed-Rad.
  \textbf{Bold} and \underline{underline} indicate the best and second-best results within each modality and metric.
  Dashes (--) denote results that are unavailable or below $0.01$.
  {R-1} results are reported in Appendix.
  }
  \vspace{3pt}
  \label{tab:inhouse_all}
  \setlength{\tabcolsep}{3.5pt}
  \small
  \resizebox{\linewidth}{!}{%
  \begin{tabular}{l *{3}{r} *{3}{r} *{3}{r} *{3}{r}}
    \toprule

    \multicolumn{13}{c}{
      \cellcolor{gray!10}\textbf{Text-similarity metrics on Report Generation}
    }\\
    \midrule

     & \multicolumn{3}{c}{\textbf{X-ray}} 
     & \multicolumn{3}{c}{\textbf{CT}} 
     & \multicolumn{3}{c}{\textbf{MRI}} 
     & \multicolumn{3}{c}{\textbf{PET/CT}} \\
     
    \cmidrule(lr){2-4}
    \cmidrule(lr){5-7}
    \cmidrule(lr){8-10}
    \cmidrule(lr){11-13}

    \textbf{Model}
    & B-4 & R-L & BERT
    & B-4 & R-L & BERT
    & B-4 & R-L & BERT
    & B-4 & R-L & BERT \\

    \midrule

    RadFM
    & 0.02 & 0.18 & 12.21
    & 0.43 & 5.83 & 56.73
    & 0.11 & 1.69 & 57.26
    & 0.06 & 28.33 & 69.49 \\

    LLaVA-Med
    & 2.53 & 23.62 & 56.28
    & 4.04 & 22.41 & 64.16
    & 0.05 & 3.57 & 59.20
    & 0.01 & 27.89 & 64.63 \\

    M3D
    & -- & -- & --
    & 3.41 & 33.05 & 66.98
    & -- & -- & --
    & 0.04 & 23.53 & 67.21 \\

    MedVersa
    & 2.22 & 26.00 & 57.30
    & 0.01 & 0.36 & 55.54
    & 0.01 & 0.26 & 53.27
    & 0.01 & 0.24 & 56.98 \\

    MedGemma~1.5
    & 0.39 & 9.19 & 50.34
    & 5.64 & 35.89 & 70.93
    & 2.19 & 14.30 & 68.65
    & 1.38 & 15.03 & 63.53 \\

    GPT-4o
    & 2.26 & 23.50 & 55.85
    & 1.88 & 26.69 & 66.29
    & 29.66 & 39.00 & 76.88
    & 31.12 & 52.76 & 81.09 \\

    \midrule

    Single (Ours)
    & \underline{14.50} & \textbf{41.08} & \underline{78.72}
    & \underline{43.75} & \underline{63.02} & \underline{84.89}
    & \textbf{53.91} & 65.49 & 89.55
    & \underline{52.24} & \textbf{72.16} & \textbf{90.73} \\

    Joint-I (Ours)
    & 10.64 & \underline{40.56} & \textbf{79.21}
    & 42.11 & 61.97 & 84.66
    & \underline{52.98} & \underline{69.16} & \underline{89.97}
    & 49.40 & \underline{71.15} & \underline{90.44} \\

    Joint-F (Ours)
    & \textbf{16.62} & 39.89 & 78.18
    & \textbf{46.06} & \textbf{63.56} & \textbf{85.07}
    & 52.96 & \textbf{69.30} & \textbf{90.10}
    & \textbf{53.30} & 70.96 & 90.14 \\

    \midrule

    \multicolumn{13}{c}{
      \cellcolor{gray!10}\textbf{Clinical metrics}}
    \\
    \midrule

     & \multicolumn{3}{c}{\textbf{X-ray}}
     & \multicolumn{3}{c}{\textbf{CT}}
     & \multicolumn{3}{c}{\textbf{MRI}}
     & \multicolumn{3}{c}{\textbf{PET/CT}} \\

    \cmidrule(lr){2-4}
    \cmidrule(lr){5-7}
    \cmidrule(lr){8-10}
    \cmidrule(lr){11-13}

    \textbf{Model}
    & P & R & F1
    & P & R & F1
    & P & R & F1
    & P & R & F1 \\

    \midrule

    GPT-4o
    & 44.81 & 45.17 & 43.65
    & 45.95 & 49.27 & 46.77
    & 43.55 & 43.97 & 42.74
    & 10.08 & 5.90 & 6.97 \\

    {DeepSeek-v4.1}
    & {46.03} &{42.41} & {40.81}
    & {\underline{48.21}} & {49.95} & {\underline{47.83}}
    & {45.36} & {44.85} & {43.84}
    & {26.83} & {18.20} & {20.16} \\

    Single (Ours)
    & \textbf{48.66} & \textbf{49.74} & \textbf{48.82}
    & \textbf{51.03} & \textbf{50.79} & \textbf{48.86}
    & \textbf{50.72} & \textbf{49.55} & \textbf{48.67}
    & \underline{68.80} & \textbf{56.24} & \underline{58.63} \\

    Joint-I (Ours)
    & 46.04 & 46.83 & 46.42
    & 46.31 & 49.86 & 46.74
    & 46.09 & 46.92 & 44.95
    & \textbf{79.47} & 52.20 & \textbf{58.95} \\

    Joint-F (Ours)
    & \underline{48.05} & \underline{48.45} & \underline{48.13}
    & 46.65 & \underline{50.01} & 47.69
    & \underline{48.87} & \underline{47.44} & \underline{44.98}
    & 67.99 & \underline{55.46} & 57.59 \\

    \bottomrule
  \end{tabular}}
   \vspace{-5pt}
\end{table*}

\begin{table}[t]
  \centering
  \caption{Generalization evaluation on translated public test sets.
  Non-Vietnamese datasets are translated into Vietnamese.
  PET/CT is unavailable due to no public counterpart.}
  \vspace{3pt}
  \label{tab:public_eval}
  \setlength{\tabcolsep}{3.5pt}
  \small
  \begin{tabular}{llrrrr}
    \toprule
    \textbf{Modality}
      & \textbf{Model}
      & \textbf{B-4}
      & \textbf{R-1}
      & \textbf{R-L}
      & \textbf{BERT} \\
    \midrule

    \multirow{2}{*}{X-ray}
      & MedGemma~1.5
      & 0.82 & 13.33 & 8.88 & 63.32 \\
      & Joint-F (Ours)
      & \textbf{8.11}
      & \textbf{31.93}
      & \textbf{24.45}
      & \textbf{74.69} \\

    \midrule

    \multirow{2}{*}{CT}
      & LLaVA-Med
      & 0.60 & 8.38 & 4.23 & 61.10 \\
      & Joint-F (Ours)
      & \textbf{28.23}
      & \textbf{58.09}
      & \textbf{34.73}
      & \textbf{77.97} \\

    \midrule

    \multirow{2}{*}{MRI}
      & M3D
      & 0.21 & 1.57 & 4.82 & 61.84 \\
      & Joint-F (Ours)
      & \textbf{10.83}
      & \textbf{39.79}
      & \textbf{27.96}
      & \textbf{73.33} \\

    \bottomrule
  \end{tabular}
  \vspace{-10pt}
\end{table}

\textbf{Clinical Evaluation.} To assess clinical relevance beyond lexical similarity, we report finding-level precision, recall, and F1 against two general-purpose baselines, GPT-4o and DeepSeek-v4.1.
All fine-tuned variants exceed GPT-4o on every modality, with the best obtaining 1.12$\times$, 1.04$\times$, 1.14$\times$, and 8.46$\times$ higher F1 on X-ray, CT, MRI, and PET/CT.
DeepSeek-v4.1 is the stronger baseline, coming within 1.0 F1 point of Single on CT and exceeding both joint models there, which suggests that templated CT reporting is partly recoverable without volumetric supervision.
It trails the best variant elsewhere, by 8.0 points on X-ray, 4.8 on MRI, and 38.8 on PET/CT, where lesion-level reporting demands supervision a general-purpose model lacks.
Single achieves the strongest modality-specific performance, while Joint-I and Joint-F remain competitive using a single multimodal architecture. 
Relative to Single, Joint-F exhibits modest clinical F1 reductions on X-ray (1.41\%), CT (2.39\%), and PET/CT (1.77\%), but a larger reduction on MRI (7.58\%), reflecting the generalization–-specialization trade-off. Nevertheless, the absolute F1 scores of contemporary baselines indicate that clinical accuracy remains a broader challenge in Vietnamese multimodal report generation.

\textbf{Generalization to Vietnamese Public Benchmarks.} 
We evaluate Joint-F on Vietnamese translations of public radiology benchmarks, covering X-ray, CT, and MRI modalities.
As reported in Table~\ref{tab:public_eval}, Joint-F consistently outperforms zero-shot baselines across all modalities.
The largest gains are observed on CT and MRI, with BLEU-4 improvements of 47.1$\times$ and 51.6$\times$, respectively, together with consistent improvements in ROUGE and BERTScore.
These results demonstrate effective generalization beyond the in-house clinical distribution. 
Joint-F also outperforms the strongest translate-then-evaluate baselines in ROUGE-L on CT-RATE (34.73 vs. 14.73), MR-RATE (27.96 vs. 11.81), and MIMIC-CXR (24.45 vs. 21.52) (Table A12). These evaluations use held-out public test sets, while Joint-F incorporates their respective training splits.

\label{sec:vqa_evaluation}
\begin{figure}[t]
  \centering
  \includegraphics[
      width=\linewidth
  ]{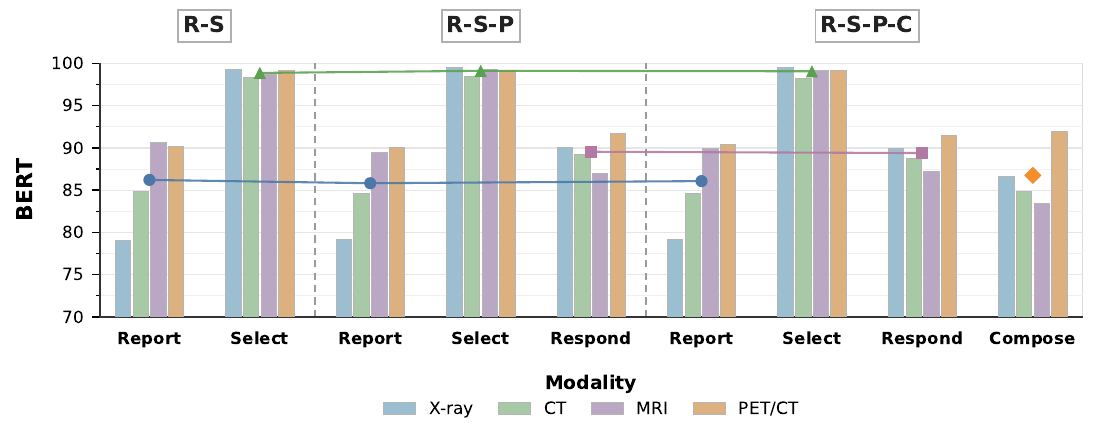}
  \vspace{-25pt}
  \caption{Cumulative training across Report Generation and VQA, measured by BERTScore.
  R, S, P, and C denote Report Generation, VQA-Select, VQA-Respond, and VQA-Compose; R-S, R-S-P, and R-S-P-C indicate progressively expanded supervision.
  Each line follows one task across the cumulative settings, averaged over the four imaging modalities.
  Per-modality scores for each metric and the baselines are reported in the Appendix.}
  \label{fig:cumulative_eval}
\end{figure}

\noindent \textbf{Visual Question Answering with Cumulative Training Data.}
To examine whether structured supervision improves multimodal reasoning, we progressively add VQA-Select, VQA-Respond, and VQA-Compose supervision on top of Report Generation.
Each configuration is trained from the same initial checkpoint.
We use BERTScore as the primary metric for semantic comparison across tasks with different output formats.
As shown in Figure~\ref{fig:cumulative_eval}, the results reveal two insights.
First, the consistent performance gap across tasks reflects increasing reasoning difficulty from report generation to selective, open-ended, and compositional VQA, supporting the proposed hierarchical design.
Second, cumulative training improves complex reasoning while preserving earlier capabilities, demonstrating effective incremental learning.

\noindent\textbf{Ablation on Training Modality Combinations.}
Table~\ref{tab:clinical_modality_combinations} compares single- and joint-modality training under matched per-modality schedules, restricting instruction tuning to Report Generation and VQA-Select to reduce cross-task confounding (Appendix~E).
Each modality benefits from at least one joint configuration, with the largest clinical F1 gains on MRI (43.71 to 45.52) and PET/CT (58.63 to 59.83). 
MRI improves in both precision and recall, while PET/CT gains primarily in precision (68.80 to 79.01), despite a slight recall reduction (56.24 to 54.81).
X-ray and CT F1 remain within 0.38 points of their single-modality references. 
However, adding PET/CT to X-ray + CT reduces CT F1 from 47.30 to 46.88, indicating that cross-modal benefits depend
on modality composition. 
Together with the GREEN improvements in Table~\ref{tab:joint_pairs}, these findings suggest that selective joint training can mitigate the generalization--specialization trade-off.

\begin{table}[t]
  \centering
  \caption{
  Clinical evaluation of different training modality combinations on ViMed-Rad. Single* denotes single-modality counterparts trained under the reduced-task recipe described in Appendix E (Report Generation and VQA-Select), with matched per-modality schedules. Precision (P), recall (R), and F1 are reported on a 0--100 scale. Bold and underline indicate the best and second-best results within each modality and metric, respectively. Dashes (--) denote unavailable results.}
  \vspace{3pt}
  \label{tab:clinical_modality_combinations}
  \setlength{\tabcolsep}{3.5pt}
  \small
    \resizebox{\linewidth}{!}{%
      \begin{tabular}{l *{4}{rrr}}
        \toprule
         & \multicolumn{3}{c}{\textbf{X-ray}}
         & \multicolumn{3}{c}{\textbf{CT}}
         & \multicolumn{3}{c}{\textbf{MRI}}
         & \multicolumn{3}{c}{\textbf{PET/CT}} \\
        \cmidrule(lr){2-4}
        \cmidrule(lr){5-7}
        \cmidrule(lr){8-10}
        \cmidrule(lr){11-13}
        \textbf{Setting}
        & P & R & F1
        & P & R & F1
        & P & R & F1
        & P & R & F1 \\
        \midrule
        Single\textsuperscript{*}
        & \underline{47.66} & \underline{48.60} & 48.01
        & 45.57 & \underline{49.81} & \underline{47.26}
        & \underline{44.42} & \underline{46.01} & \underline{43.71}
        & \underline{68.80} & \textbf{56.24} & \underline{58.63} \\
        X-ray + CT
        & \textbf{47.97} & \textbf{48.69} & \textbf{48.19}
        & \textbf{46.54} & 49.73 & \textbf{47.30}
        & -- & -- & --
        & -- & -- & -- \\
        CT + MRI
        & -- & -- & --
        & \underline{46.17} & 49.73 & 47.18
        & \textbf{45.94} & \textbf{47.21} & \textbf{45.52}
        & -- & -- & -- \\
        X-ray + CT + PET/CT
        & \underline{47.66} & 48.56 & \underline{48.05}
        & 46.06 & \textbf{49.89} & 46.88
        & -- & -- & --
        & \textbf{79.01} & \underline{54.81} & \textbf{59.83} \\
        \bottomrule
      \end{tabular}%
    }%
  \vspace{-5pt}
\end{table}

%% file: sections/06_conclusion.tex
\section{Conclusion}
We introduced \textbf{ViMed-Rad}, a Vietnamese radiology dataset of 93,781 native-DICOM studies paired with expert-authored reports across X-ray, CT, MRI, and PET/CT.
Building on it, we established \textbf{ViMed-Bench}, which couples report generation and report-grounded VQA tasks of increasing difficulty with a unified framework over four modality-specific encoders and a shared language model.
Benchmarking existing medical VLMs exposes a Vietnamese-English gap for most models, with ROUGE-L falling by more than 75\% for several of them and BERTScore by up to about a quarter on identical images, whereas supervised adaptation on ViMed-Rad improves BERTScore by 1.12-1.42$\times$ over GPT-4o and raises clinical F1 in all four modalities.
Comparing joint and modality-specific models on identical splits and evaluation protocols makes the cost of unification directly measurable: a single model retains most of the clinical accuracy of four modality-specific counterparts, indicating that planar, volumetric, and functional imaging can be served within a single framework rather than by four separate models.

\textbf{Limitations and Future Work.}
ViMed-Rad draws on national-level tertiary hospitals with broad referral catchments, but its scanners and reporting conventions remain those of a few centres, and the clinical metrics rely on an LLM extractor that radiologists validated on a sample.
Generated reports are not a substitute for radiologist review, and the Vietnamese-English gap reported here suggests that models validated in English should not be assumed safe in another clinical language.
Three questions follow: whether modality-aware routing recovers the clinical precision that joint training gives up, how far cross-modal transfer substitutes for in-modality data when none is public, as for PET/CT in most languages, and how clinical evaluation can reach radiologist-level reliability beyond English radiography.

%% file: backmatter.tex







\subsection*{AI Use Statement}

We comply with the ICLR 2027 policy regarding the use of
generative AI in research and manuscript preparation.

\subsection*{Ethics Statement}

This research follows the ICLR Code of Ethics. As our study
involves retrospective medical imaging data, we recognize
the importance of patient confidentiality, data protection,
and responsible data use. We adhere to applicable ethical
standards and data usage requirements. The proposed dataset
and framework are intended solely for research purposes
and are not designed for direct clinical decision-making.
We acknowledge potential concerns regarding privacy,
dataset bias, and unintended clinical applications, and
emphasize the responsible use of our research outputs.



\bibliography{reference}
\bibliographystyle{iclr2027_conference}

%% file: sections/07_appendix.tex
\providecommand{\revision}[1]{\textcolor{blue}{#1}}

\appendix
\renewcommand{\thetable}{A\arabic{table}}
\renewcommand{\theHtable}{appendix.\arabic{table}}
\setcounter{table}{0}

\section{Additional Dataset Details}
\label{app:data}

\FloatBarrier
\subsection{Data Sources and Cohort Construction}
\label{app:cohort}

\begin{figure}[thpb]
  \centering
  \includegraphics[width=\linewidth]{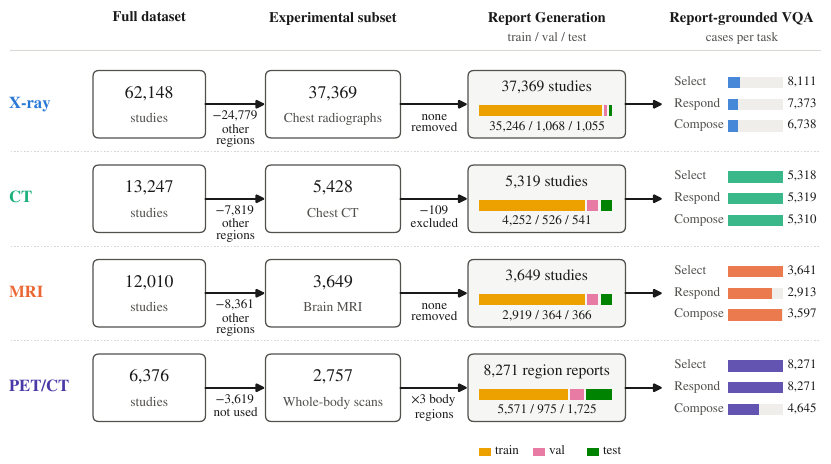}
  \caption{From the \revision{full cohort} to the benchmark splits. Negative numbers under
  the arrows count studies that are not used in the experiments; they remain in
  the released dataset. VQA bars are relative to Report Generation.}
  \label{fig:cohort}
\end{figure}

\paragraph{\revision{Benchmark subset}.}
ViMed-Rad is released with all anatomical regions (Figure~\ref{fig:body_part_distribution}). For the
experiments, we restrict each modality to one region, which reduces anatomical
variability for a given amount of data and allows each modality to be scored
with a region-specific clinical schema (Appendix~\ref{app:clinical}). The chest
X-ray and chest CT subsets contain the requests whose ordered procedure covers
the chest (37,369 and 5,428 studies). The brain MRI subset contains the requests
for brain MRI with at least one series mapped to T1, T2, FLAIR or T1c (3,649 of
3,657 requests); 99.3\% of them carry a \texttt{HEAD} or \texttt{BRAIN}
\texttt{BodyPartExamined} tag. For PET/CT, we use the 2,757 of 6,376 whole-body scans. PET/CT reports
describe the findings region by region, so each scan and its report are divided
into head and neck, chest, and abdomen and pelvis pairs. The PET/CT counts of the
benchmark tasks (Section~3.2) are therefore region reports; for example, the 5,571 training reports
come from 1,857 scans. Of the 5,428 chest CT studies, 5,319 enter the benchmark
splits. Figure~\ref{fig:cohort} and
\revision{Table~\ref{tab:splits} gives the resulting counts.}

\paragraph{Splits.}
The DICOM \texttt{PatientID} is replaced by a different pseudonymous code in every
study, so patients are grouped by the hashed RIS patient identifier, and every
modality is split at the patient level. Under this key, 10.3\%, 9.8\% and 4.6\%
of the X-ray, CT and MRI patients have more than one study in the same modality.

\paragraph{Public data.}
The Cross-Lingual Alignment set contains 41,077 MIMIC-CXR studies (36,000 / 1,808
/ 3,269 for training, validation and test) and 10,636 CT-RATE volumes (7,597 /
1,501 / 1,538, from 3,154 / 629 / 675 patients). CT-RATE does not
release test reports, so its official validation set (1,304 patients) is split by
patient into our validation and test sets. Joint-F additionally uses 800 / 100 /
100 MR-RATE studies with translated reports; they are not part of the
Cross-Lingual Alignment set, and Table~\ref{tab:public_eval} reports their test
results.
\newcommand{\ViMedTableJoint}{%
\begin{table}[t]
  \centering
  \begingroup
  \caption{Joint versus single-modality training under a matched training recipe ($\times 100$). Single\textsuperscript{*} denotes single-modality counterparts distinct from those in Table~4, trained with instruction tuning restricted to Report Generation and VQA-Select and matched per-modality schedules, as described in Appendix~E. $\Delta$GREEN: paired difference to Single\textsuperscript{*} [95\% patient-level bootstrap CI]. False findings: per report, lower is better. Bold: best per column.}
  \label{tab:joint_pairs}
  \resizebox{\linewidth}{!}{%
  \begin{tabular}{@{}lcccccccccccc@{}}
    \toprule
    & \multicolumn{3}{c}{X-ray} & \multicolumn{3}{c}{CT} & \multicolumn{3}{c}{PET/CT} & \multicolumn{3}{c}{MRI} \\
    \cmidrule(lr){2-4} \cmidrule(lr){5-7} \cmidrule(lr){8-10} \cmidrule(l){11-13}
    Training modalities & R-L & BERT & GREEN & R-L & BERT & GREEN & R-L & BERT & GREEN & R-L & BERT & GREEN \\
    \midrule
    Single\textsuperscript{*}
      & 40.69 & 78.73 & 57.17
      & 53.35 & 80.57 & 32.86
      & \textbf{70.74} & \textbf{90.02} & \textbf{62.02}
      & 65.49 & 89.55 & 62.24 \\
    X-ray + CT
      & \textbf{41.40} & 79.11 & 57.28
      & 61.98 & 84.65 & 44.67
      & -- & -- & --
      & -- & -- & -- \\
    X-ray + CT + PET/CT
      & 41.23 & \textbf{79.34} & \textbf{58.75}
      & 61.99 & 84.59 & \textbf{45.32}
      & 69.62 & 89.81 & 61.08
      & -- & -- & -- \\
    CT + MRI

      & -- & -- & --
      & \textbf{62.68} & \textbf{84.90} & 44.96
      & -- & -- & --
      & \textbf{71.76} & \textbf{91.37} & \textbf{65.17} \\
    \midrule
    \multicolumn{13}{@{}l}{\textit{$\Delta$GREEN vs.\ Single\textsuperscript{*} [95\% CI]}} \\
    X-ray + CT
      & \multicolumn{3}{c}{$+0.1$ [$-0.8$, $+1.0$]}
      & \multicolumn{3}{c}{$\mathbf{+11.8}$ [$+9.9$, $+13.6$]}
      & \multicolumn{3}{c}{--}
      & \multicolumn{3}{c}{--} \\
    X-ray + CT + PET/CT
      & \multicolumn{3}{c}{$\mathbf{+1.6}$ [$+0.8$, $+2.4$]}
      & \multicolumn{3}{c}{$\mathbf{+12.5}$ [$+10.8$, $+14.1$]}
      & \multicolumn{3}{c}{$-0.9$ [$-1.6$, $-0.3$]}
      & \multicolumn{3}{c}{--} \\
    CT + MRI
      & \multicolumn{3}{c}{--}
      & \multicolumn{3}{c}{$\mathbf{+12.1}$ [$+10.3$, $+13.9$]}
      & \multicolumn{3}{c}{--}
      & \multicolumn{3}{c}{$\mathbf{+2.9}$ [$+0.9$, $+4.9$]} \\
    \midrule
    \multicolumn{13}{@{}l}{\textit{False findings per report}} \\
    Single\textsuperscript{*}
      & \multicolumn{3}{c}{0.55} & \multicolumn{3}{c}{1.84} & \multicolumn{3}{c}{0.19} & \multicolumn{3}{c}{0.81} \\
    X-ray + CT
      & \multicolumn{3}{c}{0.49} & \multicolumn{3}{c}{0.74} & \multicolumn{3}{c}{--} & \multicolumn{3}{c}{--} \\
    X-ray + CT + PET/CT
      & \multicolumn{3}{c}{\textbf{0.39}} & \multicolumn{3}{c}{\textbf{0.72}} & \multicolumn{3}{c}{\textbf{0.18}} & \multicolumn{3}{c}{--} \\
    CT + MRI
      & \multicolumn{3}{c}{--} & \multicolumn{3}{c}{0.73} & \multicolumn{3}{c}{--} & \multicolumn{3}{c}{\textbf{0.68}} \\
    \bottomrule
  \end{tabular}}
\endgroup
\end{table}
}

\newcommand{\ViMedTableInputs}{%
\begin{table*}[t]
\centering
\caption{\revision{Native image input of the zero-shot baselines, as specified in their original publications.}}
\label{tab:baseline_inputs}
\renewcommand{\arraystretch}{1.15}
\setlength{\tabcolsep}{4pt}
\footnotesize
{
\begin{tabular}{l p{0.30\linewidth} p{0.15\linewidth} p{0.15\linewidth} p{0.15\linewidth}}
\toprule
\textbf{Model} & \textbf{Native input} & \textbf{X-ray} & \textbf{CT} & \textbf{MRI} \\
\midrule
RadFM        & 2D and 3D; 3D ViT                            & $512{\times}512$, depth 4      & $256{\times}256{\times}D$, $D{\le}64$ & $256{\times}256{\times}D$, $D{\le}64$ \\
LLaVA-Med    & Single 2D image; CLIP ViT                    & Single image                   & --                                    & -- \\
MedVersa     & 2D (Swin-B) and 3D (3D U-Net); $224{\times}224$ & Multi-view, $224{\times}224$ & Seg.\ only$^\dagger$                  & Seg.\ only$^\dagger$ \\
M3D    & 3D CT; 3D ViT                                & --                             & $32{\times}256{\times}256$            & -- \\
MedGemma~1.5 & 2D, $896{\times}896$; volumes as 2D slices   & Frontal (+ prior)              & ${\le}85$ axial slices                & ${\le}85$ axial slices \\
\bottomrule
\end{tabular}
}

\vspace{2pt}
{\footnotesize -- : not supported. $^\dagger$3D encoder trained for segmentation only; no CT/MRI report generation.\par}
\end{table*}
}

\newcommand{\ViMedTableTranslated}{%
\begin{table*}[t]
\centering
\caption{\revision{
Zero-shot performance of medical VLMs on public radiology benchmarks
(B-4 / R-1 / R-L / BERT, $\times100$).
Each model generates reports in English, which are translated into
Vietnamese either by an LLM (DeepSeek) or by a conventional
machine-translation system (NLLB-200, 1.3B), and evaluated against
Vietnamese references.
}}
\label{tab:baseline_deepseek_combined}

\renewcommand{\arraystretch}{1.15}
\setlength{\tabcolsep}{2.75pt}
\scriptsize

{
\resizebox{\linewidth}{!}{%
\begin{tabular}{c|l|l| *{4}{r} *{4}{r} *{4}{r}}
\toprule
&
&
&
\multicolumn{4}{c}{\textbf{IU X-ray}}
&
\multicolumn{4}{c}{\textbf{MIMIC-CXR}}
&
\multicolumn{4}{c}{\textbf{ViX-Ray}}
\\
\cmidrule(lr){4-7}
\cmidrule(lr){8-11}
\cmidrule(lr){12-15}

&
\textbf{Model}
&
\textbf{Transl.}
&
B-4 & R-1 & R-L & BERT
&
B-4 & R-1 & R-L & BERT
&
B-4 & R-1 & R-L & BERT
\\
\midrule

\multirow{8}{*}{%
  \rotatebox[origin=c]{90}{%
    \makecell[c]{\textbf{2D}\\\textbf{Imaging}}%
  }%
}
& \multirow{2}{*}{RadFM}
& DeepSeek
& 15.32 & 38.37 & 29.10 & 76.02
& 1.72 & 14.06 & 9.74 & 63.07
& 0.04 & 4.65 & 3.68 & 60.10
\\
&
& NLLB
& 7.53 & 29.07 & 21.55 & 73.79
& 0.61 & 11.33 & 7.50 & 63.66
& 0.02 & 4.45 & 3.84 & 60.82
\\
\cmidrule(lr){2-15}

& \multirow{2}{*}{LLaVA-Med}
& DeepSeek
& 0.62 & 8.13 & 4.94 & 64.51
& 1.83 & 18.90 & 10.48 & 67.63
& 0.58 & 15.38 & 10.97 & 66.76
\\
&
& NLLB
& 0.32 & 7.46 & 4.53 & 64.32
& 1.14 & 17.80 & 9.93 & 67.38
& 0.11 & 15.09 & 10.94 & 66.32
\\
\cmidrule(lr){2-15}

& \multirow{2}{*}{MedVersa}
& DeepSeek
& 17.05 & 43.19 & 31.81 & 77.53
& 11.56 & 32.90 & 21.52 & 73.31
& 1.98 & 20.13 & 13.61 & 69.83
\\
&
& NLLB
& 8.96 & 32.99 & 24.59 & 75.22
& 4.56 & 26.57 & 16.38 & 71.47
& 0.84 & 17.71 & 11.84 & 68.94
\\
\cmidrule(lr){2-15}

& \multirow{2}{*}{MedGemma~1.5}
& DeepSeek
& 10.69 & 40.68 & 30.01 & 75.34
& 3.98 & 28.07 & 17.61 & 69.85
& 0.81 & 14.39 & 8.20 & 64.89
\\
&
& NLLB
& 4.61 & 30.02 & 21.23 & 73.55
& 1.58 & 22.93 & 13.52 & 69.18
& 0.56 & 12.75 & 7.48 & 64.46
\\

\midrule


&
&
&
\multicolumn{4}{c}{\textbf{CT-RATE (CT)}}
&
\multicolumn{4}{c}{\textbf{BIMCV-R (CT)}}
&
\multicolumn{4}{c}{\textbf{MR-RATE (MRI)}}
\\
\cmidrule(lr){4-7}
\cmidrule(lr){8-11}
\cmidrule(lr){12-15}

&
\textbf{Model}
&
\textbf{Transl.}
&
B-4 & R-1 & R-L & BERT
&
B-4 & R-1 & R-L & BERT
&
B-4 & R-1 & R-L & BERT
\\
\midrule

\multirow{8}{*}{%
  \rotatebox[origin=c]{90}{%
    \makecell[c]{\textbf{3D}\\\textbf{Volumetric}}%
  }%
}
& \multirow{2}{*}{RadFM}
& DeepSeek
& 0.29 & 13.96 & 8.28 & 62.16
& 0.36 & 10.66 & 6.70 & 58.65
& 0.12 & 15.31 & 9.20 & 60.66
\\
&
& NLLB
& 0.14 & 11.53 & 7.53 & 63.53
& 0.33 & 9.40 & 6.06 & 59.82
& 0.10 & 14.73 & 8.88 & 61.14
\\
\cmidrule(lr){2-15}

& \multirow{2}{*}{LLaVA-Med}
& DeepSeek
& 2.27 & 24.07 & 11.40 & 66.85
& 0.87 & 16.35 & 7.63 & 63.32
& 1.59 & 21.30 & 10.09 & 64.70
\\
&
& NLLB
& 1.41 & 20.61 & 10.22 & 66.74
& 0.74 & 16.54 & 7.69 & 63.51
& 1.24 & 19.52 & 9.30 & 63.09
\\
\cmidrule(lr){2-15}

& \multirow{2}{*}{M3D}
& DeepSeek
& 5.70 & 38.39 & 14.73 & 71.60
& 2.32 & 23.62 & 9.89 & 67.10
& 3.03 & 28.56 & 11.81 & 67.89
\\
&
& NLLB
& 3.54 & 33.94 & 13.34 & 70.33
& 1.62 & 22.75 & 9.47 & 67.10
& 2.03 & 25.58 & 10.85 & 67.20
\\
\cmidrule(lr){2-15}

& \multirow{2}{*}{MedVersa}
& DeepSeek
& 0.33 & 10.25 & 6.05 & 62.85
& 0.83 & 10.69 & 7.28 & 64.00
& 0.00 & 4.52 & 3.29 & 61.48
\\
&
& NLLB
& 0.29 & 9.55 & 5.99 & 62.95
& 0.41 & 9.40 & 6.37 & 63.57
& 0.01 & 4.28 & 2.85 & 60.97
\\

\bottomrule
\end{tabular}%
}}

\vspace{4pt}

\begin{minipage}{\textwidth}
\footnotesize
\centering
\revision{
B-4, R-1, R-L and BERT denote BLEU-4, ROUGE-1,
ROUGE-L and BERT, respectively; higher is better.
All models generate English reports, which are then translated into Vietnamese.
DeepSeek: LLM-based EN$\to$VI translation;
NLLB: conventional machine translation with NLLB-200 (distilled, 1.3B).
}
\end{minipage}

\end{table*}
}

\begin{table}[t]
\centering\small
\caption{\revision{Benchmark subset by split. Patients are counted within each modality; splits are patient-disjoint. One study gives one report-generation (RG) target, except PET/CT, where each study (one whole-body scan) gives three region reports. VQA columns count the targets that carry items of that task.}}
\label{tab:splits}
\begin{tabular}{ll rrr rrr}
\toprule
 & & & & & \multicolumn{3}{c}{VQA targets} \\
\cmidrule(lr){6-8}
Modality & Split & Patients & Studies & RG targets & Select & Respond & Compose \\
\midrule
X-ray & Train & 32,718 & 35,246 & 35,246 & 5,991 & 5,250 & 4,769 \\
 & Val & 932 & 1,068 & 1,068 & 1,066 & 1,068 & 962 \\
 & Test & 920 & 1,055 & 1,055 & 1,054 & 1,055 & 1,007 \\
 & \textit{Total} & 34,570 & 37,369 & 37,369 & 8,111 & 7,373 & 6,738 \\
\midrule
CT & Train & 3,945 & 4,252 & 4,252 & 4,251 & 4,252 & 4,243 \\
 & Val & 493 & 526 & 526 & 526 & 526 & 526 \\
 & Test & 493 & 541 & 541 & 541 & 541 & 541 \\
 & \textit{Total} & 4,931 & 5,319 & 5,319 & 5,318 & 5,319 & 5,310 \\
\midrule
MRI & Train & 2,919 & 2,919 & 2,919 & 2,911 & 2,329 & 2,871 \\
 & Val & 364 & 364 & 364 & 364 & 291 & 363 \\
 & Test & 365 & 366 & 366 & 366 & 293 & 363 \\
 & \textit{Total} & 3,648 & 3,649 & 3,649 & 3,641 & 2,913 & 3,597 \\
\midrule
PET/CT & Train & 1,578 & 1,857 & 5,571 & 5,571 & 5,571 & 2,754 \\
 & Val & 325 & 325 & 975 & 975 & 975 & 166 \\
 & Test & 279 & 575 & 1,725 & 1,725 & 1,725 & 1,725 \\
 & \textit{Total} & 2,182 & 2,757 & 8,271 & 8,271 & 8,271 & 4,645 \\
\bottomrule
\end{tabular}
\end{table}

\revision{Table~\ref{tab:splits} gives patients, studies, report-generation targets and VQA targets per split.}

\FloatBarrier
\subsection{Dataset Statistics}
\label{app:stats}

\revision{Table~\ref{tab:acquisition} gives cohort and acquisition statistics for the full cohorts.}
Two properties matter for the benchmark. First, the scanners are few: nearly all
radiographs come from one vendor and all MRI from another, so the benchmark does
not measure robustness to acquisition hardware. Second, CT slice thickness is
bimodal, with 43.6\% of series at 1.25\,mm or less and most of the rest at
3 to 5\,mm.

\begin{table}[t]
\centering\footnotesize
\begin{threeparttable}
\caption{\revision{Cohort and acquisition statistics of the full cohorts, read from the DICOM headers. Medians (Q1-Q3) are over series; percentages are over studies, except X-ray manufacturer, model and protocol shares, which are over all stored DICOM objects. X-ray, CT and MRI come from one hospital (2025); PET/CT comes from a second hospital.}}
\label{tab:acquisition}
\begin{tabularx}{\textwidth}{@{}>{\raggedright\arraybackslash}p{2.5cm}*{4}{>{\raggedright\arraybackslash}X}@{}}
\toprule
 & X-ray & CT & MRI & PET/CT \\
\midrule
Studies (cohort / with header) & 62,148 / 61,877 & 13,247 / 10,785\tnote{a} & 12,010 / 11,995 & 6,376 / 6,376 \\
Patients with $>$1 study (\%) & 10.3 & 9.8 & 4.6 & 2.9 \\
Age, median (\revision{Q1-Q3}), years & \revision{46 (33-59)} & \revision{55 (42-65)} & \revision{51 (39-62)} & \revision{60 (50-67)} \\
Age missing (\%) & 6.2 & 0.0 & 0.0 & 0.0 \\
Acquisition years & 2025 & 2025 & 2025 & \revision{2017-2021, 2023-2025} \\
\midrule
Manufacturer & Canon 96.3\%; Agfa 3.7\% & Siemens 61.9\%; GE 36.9\%; Philips 1.1\% & Siemens 100\% & GE 99.9\% \\
Main scanner models & [model] 96.3\%; DXD40\_1000C 3.7\% & SOMATOM Definition AS+ 40\%; Revolution Frontier 27\%; SOMATOM Scope 22\%; Revolution Apex 11\% & Amira 53\%; Verio 24\%; Altea 12\%; Vida 11\% & Discovery 710 69\%; Discovery STE 31\% \\
Field strength / tracer & -- & -- & 1.5\,T 65\%; 3\,T 35\% & FDG 100\% \\
In-plane matrix (median) & 3048$\times$2439 & 512$\times$512 & 320$\times$312 & PET 256$\times$256 (99.6\%) \\
Pixel spacing, mm & \revision{0.125 (0.125-0.125)} & \revision{0.646 (0.469-0.703)} & \revision{0.729 (0.573-0.99)} & \revision{PET 2.73 (1.95-2.73); CT 0.977 (0.977-1.37)} \\
Slice thickness, mm & -- & 1.5 \revision{(1-5)}; $\le$1.25\,mm: 43.6\% & \revision{4 (3-5)} & PET 3.27; CT 3.75 \\
Tube voltage, kVp & \revision{85 (74-92)} & \revision{120 (120-120)} & -- & CT \revision{140 (120-140)} \\
Contrast-enhanced studies (\%) & -- & 22.0 & 13.8 & -- \\
Other protocol information & DX 88.8\%, CR 11.2\%; AP 44.5\%, PA 35.5\%, LL 2.3\%, view unspecified 17.6\% & Kernels include STANDARD, B30f and H31s & 2D 75\%, 3D 25\%; axial 54\% & Injected activity 318 \revision{(281-355)} MBq; uptake time 72 \revision{(65-81)} min \\
\bottomrule
\end{tabularx}
\begin{tablenotes}\footnotesize
\item[a] [Reason to be supplied for 2,462 CT studies without headers.]
\end{tablenotes}
\end{threeparttable}
\end{table}

\paragraph{Reports.}
Table~\ref{tab:reports} summarizes the reports of the full cohorts. X-ray reports
are mostly impression-only: 24.1\% have a findings section, and 53.1\% have
a normal impression. They are also highly repetitive: 71.2\% of
X-ray studies share their report verbatim with another study, and the ten most
frequent texts cover 31.3\%. This repetition may inflate lexical scores on
X-ray when models generate common report templates, which is why we report
clinical metrics alongside BLEU and ROUGE. Hedged statements
occur in about a quarter of CT and MRI reports, mostly \viet{\emph{theo dõi}} (to be
monitored, used for ``suspected''), \viet{\emph{nghĩ đến}} (suggestive of) and
\viet{\emph{chưa loại trừ}} (cannot be excluded).


\begin{table}[t]
  \centering
  \caption{Report statistics of the full cohorts. Length in tokens of the Qwen3
  tokenizer. Cues are matched with a Vietnamese lexicon; ``normal impression''
  is a rule-based estimate.}
  \vspace{5pt}
  \label{tab:reports}
  \scriptsize
  \begin{tabular}{@{}lccc@{}}
    \toprule
     & X-ray & CT & MRI \\
    \midrule
    Findings section present (\%) & 24.1 & 98.9 & 100.0 \\
    Report length, median [IQR] & 48 [32, 125] & 282 [204, 373] & 392 [302, 465] \\
    Report length, 95th percentile / max & 168 / 368 & 486 / 1,008 & 604 / 768 \\
    Mostly upper-case text (\%) & 74.1 & 0.5 & 0.0 \\
    Negation cue (\%) & 68.3 & 97.0 & 82.1 \\
    Uncertainty cue (\%) & 7.1 & 26.8 & 25.3 \\
    Normal impression (\%) & 53.1 & 10.6 & 6.7 \\
    Report shared verbatim with another study (\%) & 71.2 & 14.4 & 16.6 \\
    Studies covered by the 10 most frequent reports (\%) & 31.3 & 9.5 & 8.6 \\
    \bottomrule
  \end{tabular}
\end{table}

\paragraph{Report length at evaluation.}
About 29\% of the CT benchmark reports exceed 1,024 characters; we truncate
neither references nor predictions, since truncation would remove the
impression. In the MRI benchmark files, 8.2\% of the reports are cut at exactly
1,024 characters. We keep these references and truncate MRI predictions to 1,024
characters before scoring.
The cut comes from the export of the benchmark files; the RIS reports themselves
reach 768 tokens.

\paragraph{MRI sequences.}
In the brain MRI subset, T2 and FLAIR are available for almost every study (99.7\%
and 99.8\%), T1 for 92.1\% and T1c for 33.8\%. In the training split, the T1c mask
agrees with the contrast statement of the report's protocol sentence for 92.5\% of
the studies where that sentence is informative (2,333 of 2,522), but 99.8\% of
the reports also name sequences that are not encoder inputs (DWI, ADC, GRE, SWI,
TOF). We therefore do not list the available sequences in the prompt, since the
list would contradict the reference answer to questions about the protocol.

\begin{figure}[t]
  \centering
  \includegraphics[width=\linewidth]{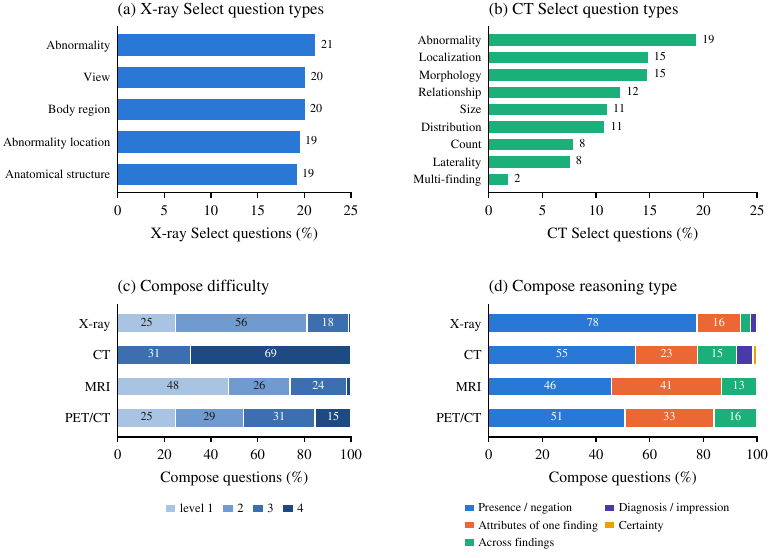}
  \caption{Composition of the VQA sets over all splits; MRI VQA-Compose is counted
  on its test split, the only one whose questions keep their labels. (a) X-ray
  VQA-Select question types; every X-ray study has one question per template, and
  the type is read from the template. (b) CT VQA-Select categories. (c) Difficulty
  of VQA-Compose, assigned by the question generator with one rubric for all
  modalities: level 1 asks for a single fact such as the presence of a finding;
  level 2 for one attribute of a finding or a finding with its location; level 3
  for two or more attributes of one finding or for two findings combined; level 4
  for three or more attributes, a synthesis across findings, or diagnostic
  reasoning under uncertainty. CT questions are restricted to levels 3 and 4.
  (d) Reasoning types of VQA-Compose, grouped from the generator labels.}
  \label{fig:vqastats}
\end{figure}

\paragraph{VQA.}
VQA-Select covers acquisition, anatomy and abnormal findings. Every X-ray study
has five VQA-Select questions, one per template: view, body region, anatomical
structure, presence of an abnormality and its location
(Figure~\ref{fig:vqastats}a). CT VQA-Select covers nine categories of findings,
the largest (abnormality) with 19\% of the questions (Figure~\ref{fig:vqastats}b).
Every VQA-Compose question carries a difficulty level from 1 to 4
(Appendix~\ref{app:vqa_gen}). CT VQA-Compose contains only levels 3 and 4 by
construction, whereas most X-ray questions are at level 2 and most MRI questions
at level 1 (Figure~\ref{fig:vqastats}c). In all modalities, presence and negation
questions form the largest VQA-Compose group (46\% to 78\%); for X-ray and CT,
most of them ask about a finding that the report explicitly rules out.

\FloatBarrier
\subsection{Image Processing}
\label{app:preproc}

\paragraph{X-ray.}
Radiographs are converted from DICOM to 8-bit grayscale JPEG using the DICOM
intensity metadata: rescale and VOI transformations, then min-max normalization.
All series that record a photometric interpretation are \texttt{MONOCHROME2}.
The model receives up to four radiographs per study (Table~\ref{tab:preproc}).

\paragraph{CT.}
Series are converted to NIfTI with \texttt{dicom2nifti} and kept only if they form
a geometrically consistent volume, which holds for 58,127 of 61,871 series
(93.9\%). Most excluded series are bolus-tracking scans (1,818) or ECG-gated
cardiac series (851); the rest are conversion failures, derived renderings, scouts
and dose reports. Voxels are kept in Hounsfield units.

\paragraph{MRI.}
Series are assigned by name to the four encoder channels (T1, T2, FLAIR and T1c),
at most one per channel.
Each volume is reoriented to RAS+, resampled to 1\,mm isotropic spacing,
skull-stripped with HD-BET and cropped to the brain mask.

\paragraph{Report normalization.}
In-house CT reports contain spelling errors, spacing issues, and fragmented
formatting. GPT-4o-mini (temperature 0) was used to rewrite reports into fluent
medical prose while preserving all findings, numbers, technical terms, and
uncertainty expressions without adding or removing clinical content. Reports
with altered content were reverted to the original text (7.1\% of 5,314 studies).
The released dataset provides the normalized reports.

\newcommand{\ViMedTableModelInputs}{%
\begin{table}[t]
  \centering
  \caption{Model inputs. Tokens are the encoder outputs passed to the shared
  resampler, which maps each study to 128 visual tokens, or 32 per available MRI
  sequence.}
  \vspace{5pt}
  \label{tab:preproc}
  \footnotesize
  \begin{tabular}{@{}lllll@{}}
    \toprule
    Modality & Encoder & Input & Intensity & Tokens \\
    \midrule
    X-ray  & MedSigLIP & up to 4 images, $448\times448$ & min-max & 256 per image \\
    CT     & ViT-3D    & one series, $32\times256\times256$ & percentile window & 256 \\
    MRI    & M2FTrans  & 4 sequences, $128^3$ patches & z-score in brain mask & 4,096 per sequence \\
    PET/CT & CT-ViT    & one region, $140\times480\times480$ & scaled to $[0,1]$ & 1,008 \\
    \bottomrule
  \end{tabular}
\end{table}
}

\FloatBarrier
\subsection{De-identification}
\label{app:privacy}
\paragraph{DICOM headers.}
DICOM headers contain patient identifiers, study information, acquisition
parameters, and scanner metadata. We removed direct identifiers such as
\texttt{PatientName} and \texttt{PatientID}, replacing them with study-specific
codes. Remaining metadata used for model development include acquisition dates,
series information, and imaging-related attributes.

\paragraph{Reports.}
A pattern audit of all reports finds no phone number, e-mail address, URL or
digit string of seven or more digits. Date strings occur in a small fraction of
the reports, almost always in comparisons with a prior examination, and person
titles followed by a name are rare.

\FloatBarrier

\section{VQA Dataset Construction}
\label{app:vqa}

\FloatBarrier
\subsection{Generation Procedure}
\label{app:vqa_gen}

All VQA items are generated from the paired report, so every answer is supported
by the report. The three tasks differ in the scaffolding they leave the model.
VQA-Select gives four candidates, of which one is correct. VQA-Respond removes
the candidates and asks for a short free-text answer. VQA-Compose asks questions
that combine several fields of the structured report, and each of them carries a
difficulty level.

\paragraph{VQA-Compose and its difficulty levels.}
VQA-Compose questions are generated by GPT-4o-mini from the structured findings
that the clinical schemas of Appendix~\ref{app:clinical_schema} extract from the
reference report, together with the report text. For each question, the generator
returns the answer, the reasoning type, the schema fields needed to answer it and
a difficulty level, following a rubric shared by all modalities:
\begin{itemize}[leftmargin=*,topsep=2pt,itemsep=1pt,parsep=0pt]
  \item Level 1: a single fact, such as the presence or absence of one finding.
  \item Level 2: one attribute of a finding, or a finding together with its
  location.
  \item Level 3: two or more attributes of the same finding, or two findings that
  must be combined.
  \item Level 4: a rich characterization with three or more attributes, a
  synthesis across findings, or diagnostic reasoning that accounts for
  uncertainty.
\end{itemize}

\FloatBarrier
\subsection{Representative Examples}
\label{app:vqa_examples}

\begin{figure*}[t]
    \centering
    \includegraphics[width=\textwidth]{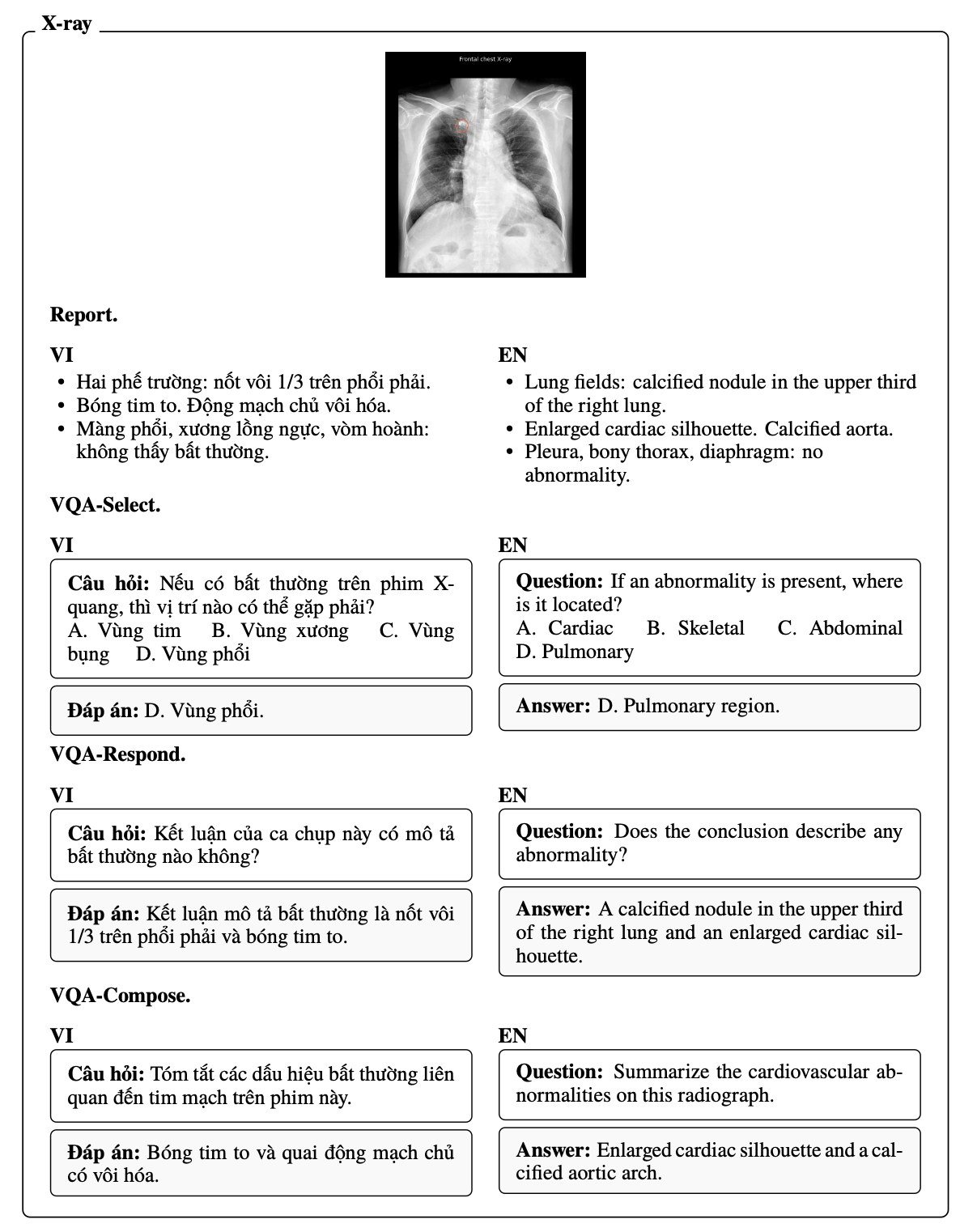}
    \caption{Report and VQA examples for chest X-ray.}
    \label{fig:xray_examples}
\end{figure*}

\begin{figure*}[t]
    \centering
    \includegraphics[width=\textwidth]{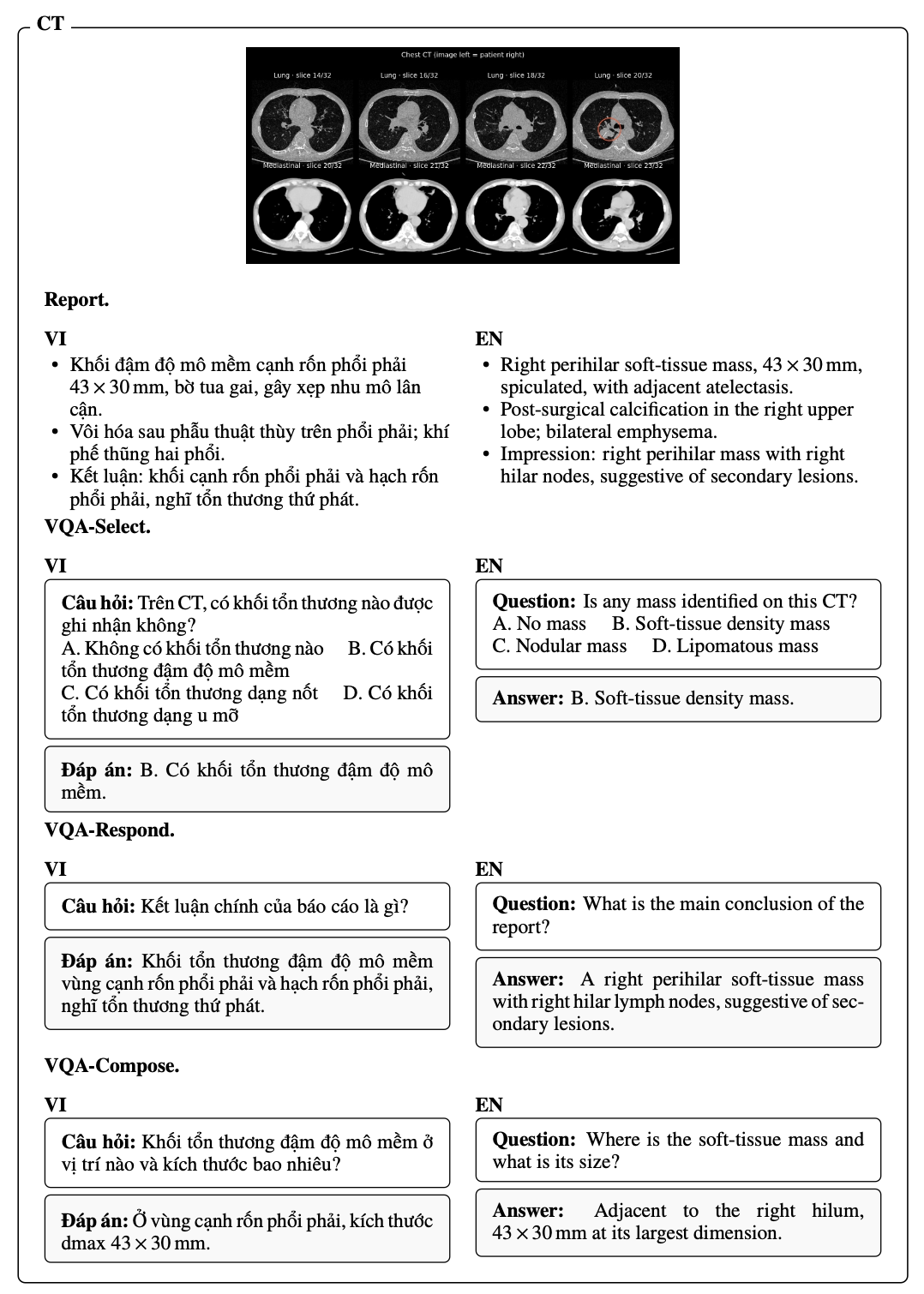}
    \caption{Report and VQA examples for chest CT.}
    \label{fig:ct_examples}
\end{figure*}

\begin{figure*}[t]
    \centering
    \includegraphics[width=\textwidth]{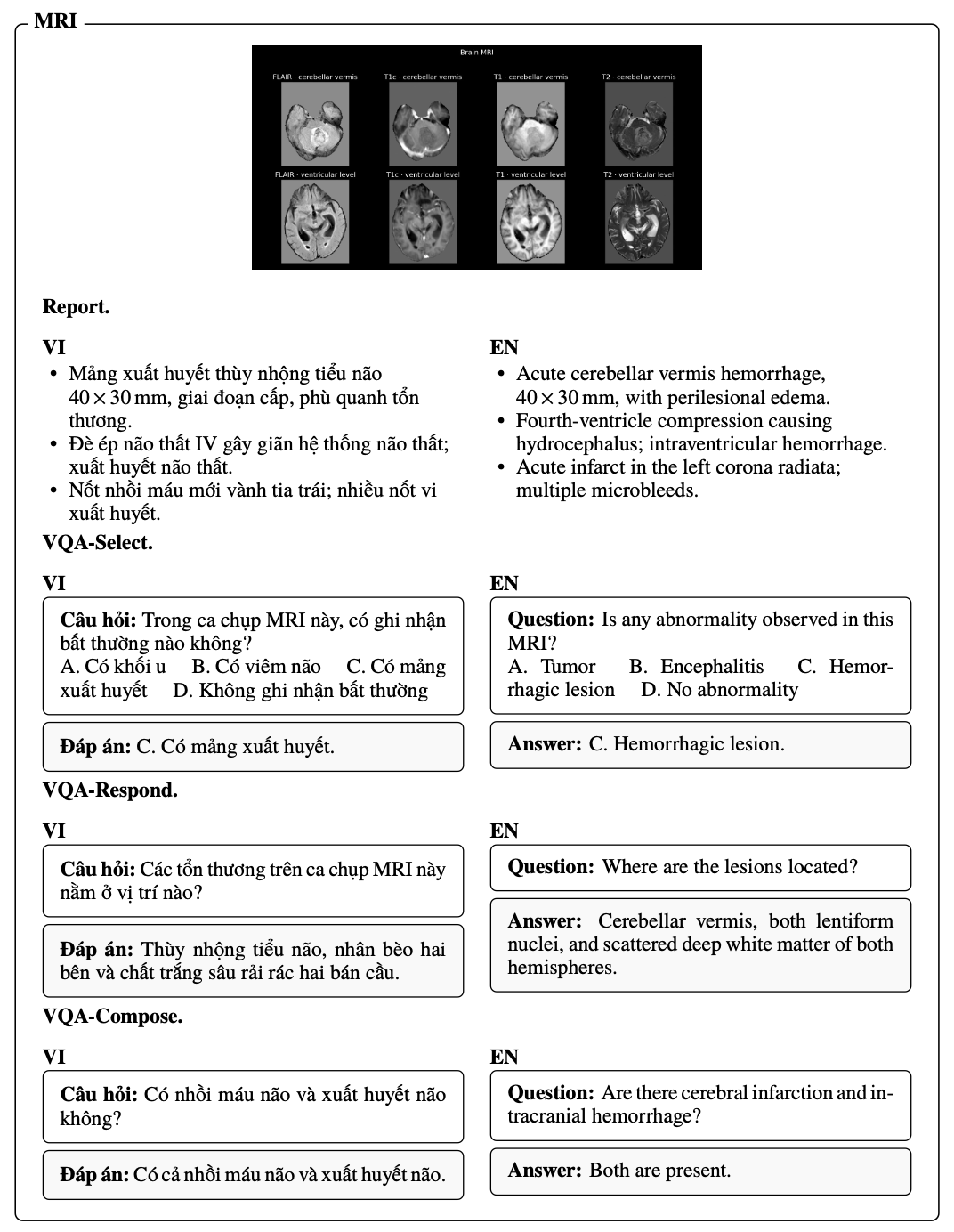}
    \caption{Report and VQA examples for brain MRI.}
    \label{fig:mri_examples}
\end{figure*}

\begin{figure*}[t]
    \centering
    \includegraphics[width=\textwidth]{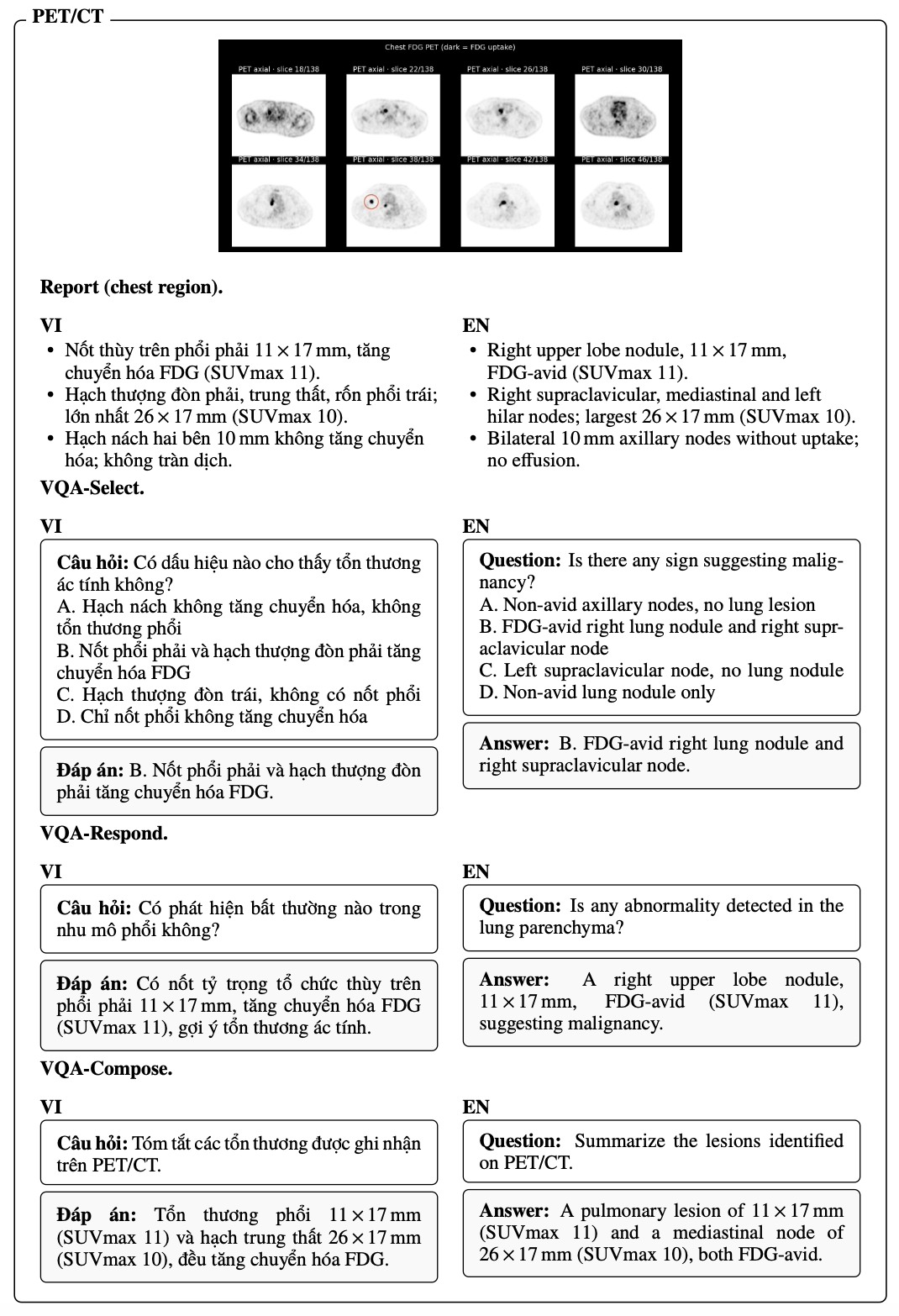}
    \caption{Report and VQA examples for PET/CT. The report is the chest region of a whole-body scan.}
    \label{fig:pet_examples}
\end{figure*}

Figures~\ref{fig:xray_examples} to~\ref{fig:pet_examples} show one test case per
modality. English translations are for readability; models are trained and
evaluated on the Vietnamese text.

\providecommand{\VizHeight}{3.4cm}
\providecommand{\BlockGap}{1.2mm}
\providecommand{\blocktitle}[1]{\par\vspace{\BlockGap}\noindent\textbf{#1}\par\vspace{0.5mm}}



\FloatBarrier

\begin{figure}[tpth]
    \centering
    \includegraphics[width=\textwidth]{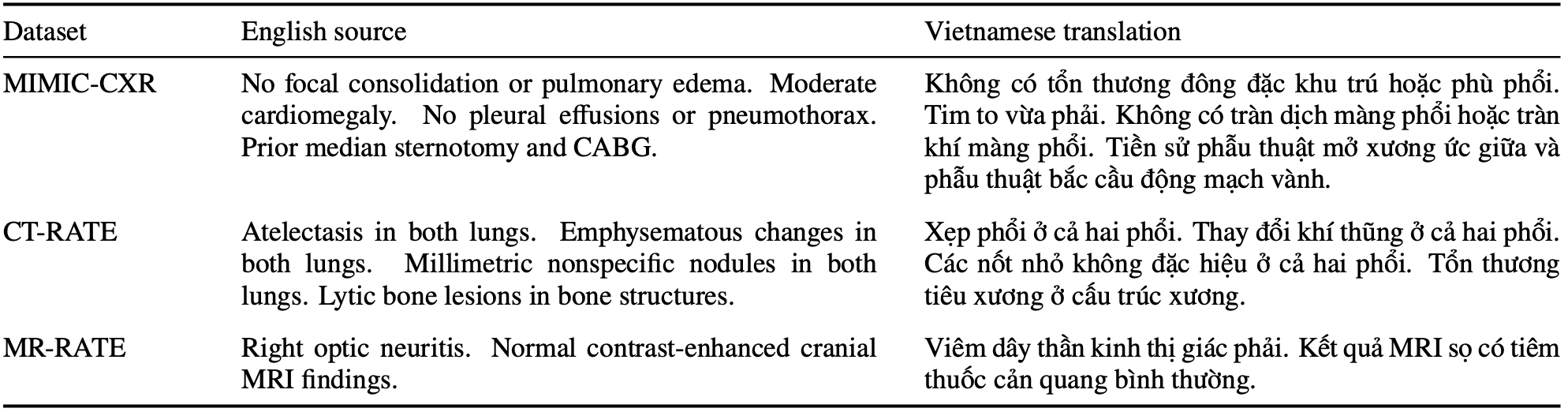}
    \caption{Examples of public reports translated with the Google Cloud Translation API, without post-editing.}
    \label{fig:translation_examples}
\end{figure}

\begin{figure}[tbth]
  \centering
  \includegraphics[width=\linewidth]{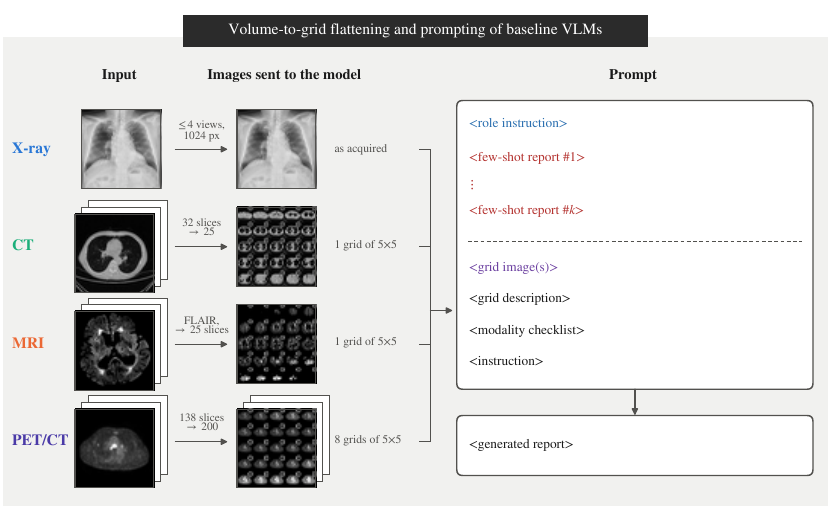}
  \caption{Input and prompt of the few-shot baselines. The grids are the actual
  inputs for the test studies of Figures~\ref{fig:xray_examples}
  to~\ref{fig:pet_examples}; the PET/CT grids are cropped and brightened for
  display.}
  \label{fig:baseline_prompting}
\end{figure}

\section{Translation Protocol}
\label{app:translation}

The in-house reports are written in Vietnamese by the reporting radiologists and
are used without translation. The English reports of the three public datasets,
41,077 MIMIC-CXR studies, 10,636 CT-RATE volumes and 1,000 MR-RATE studies, are
translated into Vietnamese with the Google Cloud Translation API, with
English as the source and Vietnamese as the target language. The same system and
settings are used for all three datasets and all splits. No large language model
is used to translate, correct or post-edit the reports.
\paragraph{Examples.}
Figure~\ref{fig:translation_examples} shows one source report and its unedited
translation for each dataset.

\section{Baseline Prompting Protocol}
\label{app:baseline_prompts}

\revision{Table~\ref{tab:baseline_inputs} lists the native input of each medical VLM and the input used in this paper.}
\ViMedTableInputs

\newtcolorbox{promptbox}[1]{enhanced, breakable, colback=black!3, colframe=black!55,
  boxrule=0.4pt, arc=1pt, left=3pt, right=3pt, top=2pt, bottom=2pt,
  fonttitle=\scriptsize\bfseries, coltitle=white, colbacktitle=black!70, title={#1}}

\paragraph{Few-shot baselines (Table~\ref{tab:inhouse_all}).}
Each prompt contains a role instruction, $k$ example reports, the image input,
and a request for a Vietnamese report. We use $k=3$ for all modalities. X-ray
examples include representative hospital-style reports (tuberculosis, pleural
effusion with cardiomegaly, and bilateral pneumonia), while MRI and PET/CT use
training reports from other patients. For MRI, the prompt additionally specifies
required findings. 2D-only models receive CT,
MRI, and PET/CT as grid images (Figure~\ref{fig:baseline_prompting}). Volumes
are converted to 8-bit images, resampled along the axial axis, and tiled into
$5\times5$ slice grids. MRI uses one FLAIR grid (25 slices), while PET/CT uses
eight grids (200 slices per region). X-ray images are directly provided, with up
to three images per study. Decoding uses temperature 0.4 for MRI and temperature
0.2 for X-ray and PET/CT, with maximum output lengths of 1,500, 1,200, and 2,000
tokens, respectively.

\paragraph{Zero-shot baselines.}
The medical VLMs of Tables~\ref{tab:baseline_results} and~\ref{tab:public_eval}
(RadFM, LLaVA-Med, M3D, MedVersa and MedGemma~1.5) receive the image and a single
instruction, without example reports, in the language of the reference. RadFM and
M3D encode the volume directly; LLaVA-Med receives 16 axial slices tiled into a
$4\times4$ grid, and MedVersa 16 axial slices as separate images; X-ray images are
passed unchanged. Decoding is greedy. GPT-4o and \revision{DeepSeek-v4.1}, the zero-shot
baselines of \revision{Tables~\ref{tab:clinical} and~\ref{tab:cumulative_by_modality}},
receive $4\times4$ grids of evenly spaced axial slices without indices, one grid
per available MRI sequence, and for PET/CT an additional coronal maximum
intensity projection. Their prompt is the task instruction of our model, preceded
by a system prompt that asks for a direct answer in Vietnamese; decoding uses
temperature 0.


The prompts below are English translations of the Vietnamese originals;
placeholders are in braces.

\begin{promptbox}{MRI (few-shot, $k=3$)}
\scriptsize
\begin{verbatim}
[system] You are a medical imaging research assistant helping evaluate an AI model's
descriptive capability on anonymized research MRI data. [...] Always provide a
descriptive response; do not decline.

[user]  Below are examples of the desired brain MRI reporting style (for format only,
NOT related to the image provided below):
Example 1: {normal report from the training split}
Example 2: {report with white-matter lesions from the training split}
Example 3: {report with a space-occupying lesion from the training split}
Now, based on the MRI below (a DIFFERENT patient), write a report in the same style:

{grid image}
You are given a 3D brain MRI (FLAIR sequence), represented as {n} grid image(s), each a
{g}x{g} tile of axial slices numbered from the top of the head to the bottom.
Describe what you observe regarding EACH of the following, without skipping any:
1. Areas of signal suggestive of infarction
2. Areas of signal suggestive of hemorrhage
3. Periventricular or subcortical white-matter signal changes
4. Any focal or space-occupying lesion
5. Ventricular size and configuration
6. Overall brain volume and sulcal width for the apparent age
Then write a complete report in Vietnamese describing the brain parenchyma, ventricular
system, midline structures, cisterns and sulci. The final answer contains ONLY the
report, in plain prose, without markdown.
\end{verbatim}
\end{promptbox}

\begin{promptbox}{PET/CT (few-shot, $k=3$, same body region)}
\scriptsize
\begin{verbatim}
[user]  You are given a 3D PET/CT input, represented as {n} grid images, each a {g}x{g}
tile of 2D slices numbered from top to bottom along the body axis. Analyze the images,
detect abnormalities and describe the lesions (FDG uptake, lymph nodes, parenchymal
lesions) as requested below:

 [Example 1]   Question: {question}   Report: {training report, same region}
 [Example 2]   [...]
 [Example 3]   [...]

[Current case] 
{8 grid images}
Question: {report-generation instruction}
Report:
\end{verbatim}
\end{promptbox}

\begin{promptbox}{X-ray (few-shot, $k=3$)}
\scriptsize
\begin{verbatim}
[system] You are an expert radiology assistant. Analyze the chest X-ray image(s) and
produce a highly concise, clinically useful report. Output no conversational filler.
The output MUST be in Vietnamese only, in the following format:
Findings: {detailed description of the lesions in Vietnamese}
Impression: {clinical conclusion in Vietnamese}

[user]  {image(s), at most 3}
You are an expert radiologist working in Vietnam. Below are examples of clinical chest
X-ray reports written entirely in Vietnamese:
 Example 1 
Findings: Nodular and infiltrative lesions in the right apical and infraclavicular
regions, with a suspected small cavity at the right apex. Normal hemidiaphragms. No
pleural effusion on either side. Heart not enlarged.
Impression: Suspected right pulmonary tuberculosis.
 Example 2 
Findings: Increased cardiothoracic ratio. Homogeneous opacity in the lower left lung,
blunted left costophrenic angle with a Damoiseau line. Right lung clear, no focal
lesion.
Impression: Cardiomegaly. Moderate left pleural effusion.
 Example 3 
Findings: Patchy heterogeneous alveolar opacities in both lower lobes. No pneumothorax
or pleural effusion. Heart and mediastinum within normal limits.
Impression: Bilateral pneumonia.
Now, please carefully describe this chest X-ray in Vietnamese, providing detailed
findings and clinical impression.
\end{verbatim}
\end{promptbox}
\begin{promptbox}{CT (few-shot, $k=3$)}
\scriptsize
\begin{verbatim}
[user]  You are given a 3D chest CT input, represented as {n} grid images, each a {g}x{g}
tile of axial slices numbered from top to bottom along the body axis. Analyze the
images, detect abnormalities and describe the lesions (lung parenchyma, nodules and
masses, pleura, mediastinum and lymph nodes) as requested below:

 [Example 1] 
Question: {question}
Report: {training report}

 [Example 2] 
Question: {question}
Report: {training report}

 [Example 3] 
Question: {question}
Report: {training report}

 [Current case] 
{n grid images}
Question: {report-generation instruction}
Report:
\end{verbatim}
\end{promptbox}

\FloatBarrier
\section{Training Details}
\label{app:training}

All variants use Qwen3-4B-Instruct-2507 in bfloat16 as the language model.
Table~\ref{tab:encoder_hparams} lists the encoder adaptation of Phases 1 and 2,
Table~\ref{tab:hparams} the settings of Phases 3 and 4, and
Table~\ref{tab:quota} the training data.

\ViMedTableModelInputs

\paragraph{Encoder adaptation (Phases 1 and 2).}
Each encoder is trained contrastively against PhoBERT embeddings of the paired
reports, with AdamW and cosine decay. For X-ray and CT, PhoBERT stays frozen and
only the projection heads and the unfrozen encoder layers are updated. MRI and
PET/CT skip Phase 1, since no comparable public data are available. M2FTrans
starts from its BraTS 2018 checkpoint and CT-ViT from the checkpoint of
\citet{nguyentoward}.

\paragraph{Alignment and instruction tuning (Phases 3 and 4).}
The encoders stay frozen from Phase 3 on, so their outputs
(Table~\ref{tab:preproc}) are extracted once and cached. An MRI study with all
four sequences loses one of them with probability 0.25, so that the model sees
missing sequences. The loss is the
cross-entropy of the response tokens, averaged within each sample before
averaging over the batch. Long reports therefore do not outweigh short answers,
and the quotas of Table~\ref{tab:quota} set the weight of each modality and task.
On one H100 GPU, Phases 3 and 4 take about 10 hours for Joint-I.

\paragraph{Sampling.}
Each epoch draws a fixed number of samples per modality, split equally over its
tasks, so that the largest modality does not dominate
(Table~\ref{tab:quota}). Joint-I uses the four in-house tasks. Joint-F adds the
translated public reports as one more task. Each Single model uses the in-house
tasks and the Joint-I quota of one modality.

\paragraph{Single models.}
The X-ray, CT and PET/CT Single models use the settings of
Table~\ref{tab:hparams} on one modality. The MRI Single model averages the
M2FTrans features over the available sequences into 64 visual tokens. It trains
the fusion module, the projector and LoRA (rank 16, $\alpha=32$) on the 2,919
training reports and one VQA question per patient (2,911 questions). The learning
rate is $10^{-4}$ for the fusion module and the projector and $10^{-5}$ for LoRA,
with an effective batch size of 8. It runs for 20 epochs, and we keep the
checkpoint with the lowest report validation loss (epoch 8).

\begin{table}[t]
  \centering
  \caption{Encoder adaptation. Phase 1 uses the translated public training
  reports (Appendix~\ref{app:cohort}) and Phase 2 the Report Generation training
  split. Only the last layers of each encoder are trained. For MRI, the last three
  layers form the deepest stage of M2FTrans. For PET/CT, they are the last two
  layers of the spatial and of the temporal transformer. Weight decay is 0.1,
  except $10^{-4}$ for X-ray. All encoders except X-ray warm up over the first
  3\% of the steps.}
  \vspace{5pt}
  \label{tab:encoder_hparams}
  \small
  \begin{tabular}{@{}lllrrrr@{}}
    \toprule
    Modality & Phase & Data & Unfrozen layers & LR & Batch & Epochs \\
    \midrule
    X-ray  & 1 & MIMIC-CXR & 1 & $1\times10^{-5}$ & 32 & 5 \\
           & 2 & In-house  & 3 & $1\times10^{-6}$ & 16 & 15 \\
    \addlinespace
    CT     & 1 & CT-RATE   & 1 & $1\times10^{-4}$ & 32 & 50 \\
           & 2 & In-house  & 4 & $5\times10^{-5}$ & 16 & 50 \\
    \addlinespace
    MRI    & 2 & In-house  & 3 & $5\times10^{-5}$ & 8 & 20 \\
    \addlinespace
    PET/CT & 2 & In-house  & 4 & $5\times10^{-5}$ & 4 & 20 \\
    \bottomrule
  \end{tabular}
\end{table}

\begin{table}[t]
  \centering
  \caption{Settings of Phases 3 and 4, shared by all variants except the MRI
  Single model.}
  \vspace{5pt}
  \label{tab:hparams}
  \small
  \begin{tabular}{@{}lll@{}}
    \toprule
     & Phase 3: alignment & Phase 4: instruction tuning \\
    \midrule
    Trained parts & adapters, resampler, projector, tags & same, plus LoRA \\
    Learning rate & $1\times10^{-4}$ & $5\times10^{-5}$ (LoRA), $5\times10^{-6}$ (visual) \\
    LoRA          & \revision{--} & rank 16, $\alpha=32$, dropout 0.05 \\
    \addlinespace
    Training      & \multicolumn{2}{l}{3 epochs, batch size 16, at most 1,024 tokens per sample} \\
    Optimizer     & \multicolumn{2}{l}{AdamW ($\beta_2=0.95$), weight decay 0.01, 3\% warmup, cosine decay} \\
    Checkpoint    & \multicolumn{2}{l}{lowest validation loss} \\
    Decoding      & \multicolumn{2}{l}{greedy} \\
    \bottomrule
  \end{tabular}
\end{table}

\begin{table}[t]
  \centering
  \caption{Training data. The in-house columns give the training studies of each
  task (Table~\revision{\ref{tab:splits}}) and the Public column the translated public
  training reports (Appendix~\ref{app:cohort}), used by Joint-F only. The last two
  columns give the samples drawn per epoch, split equally over the tasks. The MRI
  Single model is described in the text.}
  \vspace{5pt}
  \label{tab:quota}
  \small
  \setlength{\tabcolsep}{4pt}
  \begin{tabular}{@{}lrrrrrrr@{}}
    \toprule
     & \multicolumn{4}{c}{In-house training studies} & & \multicolumn{2}{c}{Samples per epoch} \\
    \cmidrule(lr){2-5} \cmidrule(l){7-8}
    Modality & Report & Select & Respond & Compose & Public & Joint-I & Joint-F \\
    \midrule
    X-ray  & 35,246 & 5,991 & 5,250 & 4,769 & 36,000 & 12,000 & 15,000 \\
    CT     & 4,252  & 4,251 & 4,252 & 4,243 & 7,597  & 12,000 & 15,000 \\
    MRI    & 2,919  & 2,911 & 2,329 & 2,871 & 800    & 10,000 & 12,500 \\
    PET/CT & 5,571  & 5,571 & 5,571 & 2,754 & \revision{--}     & 5,736  & 5,736 \\
    \bottomrule
  \end{tabular}
\end{table}

\paragraph{\protect\revision{Modality-Combination Ablation.}}
\revision{%
We follow the training recipe described above and restrict Phase~4
instruction tuning to Report Generation and VQA-Select to reduce cross-task
confounding. We match the per-modality training schedule between the joint
runs and their corresponding ablation-specific single-modality runs.
We evaluate three joint configurations: X-ray + CT, CT + MRI, and
X-ray + CT + PET/CT. Clinical precision, recall, and F1 are reported in
Table~\ref{tab:clinical_modality_combinations}, and GREEN and text-similarity
metrics are reported in Appendix~G.2.%
}
\section{Clinical Evaluation Protocol}
\label{app:clinical}

\begin{figure}[t]
  \centering
  \includegraphics[width=\linewidth]{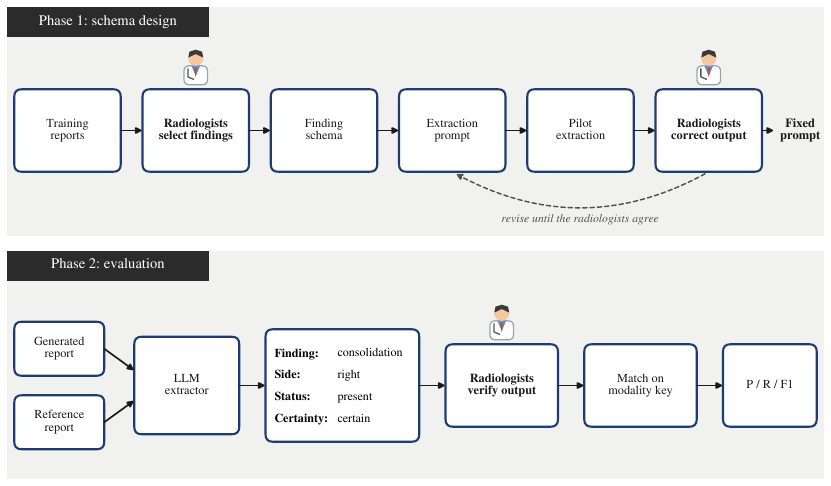}
  \caption{Clinical evaluation protocol with radiologists in both phases.}
  \label{fig:clinical_protocol}
\end{figure}

Lexical metrics reward wording rather than clinical content, so we also compare
the generated and the reference report at the level of findings
(Figure~\ref{fig:clinical_protocol}). Radiologists take part twice: they decide
what is extracted before any model is scored, and they verify what the extractor
returns.

\paragraph{Phase 1: Schema Design.}
Radiologists listed, for each modality, the findings a report should cover and
their attributes, such as location or margin. Each checklist becomes a JSON
schema in which a finding has a status (present, absent, or null if not
mentioned), attributes and a certainty label. We ran the extraction prompt on
50 training reports per modality. Radiologists compared the output
with the source reports, and each disagreement was fixed by a rule or a term
mapping. For CT, nine
reports rewritten by a radiologist to state every attribute serve as a gold set.

\begin{figure}[t]
  \centering
  \includegraphics[width=\linewidth]{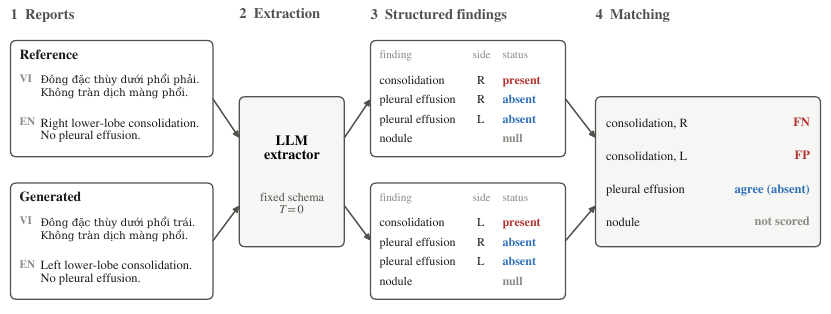}
  \caption{Worked example. The correct finding on the wrong side counts as one
  false negative and one false positive; a finding that neither report mentions
  is not scored.}
  \label{fig:clinical_pipeline}
\end{figure}

\paragraph{Phase 2: Evaluation.}
The fixed prompt reads the reference and the prediction in separate calls. The
extractor is GPT-4o in JSON mode at temperature 0 for X-ray, CT and PET/CT.
For MRI it runs at the default temperature and re-queries up to three times when
a value falls outside the options of a field. Radiologists checked
100 extracted records per modality and corrected 6\% of
them. Figure~\ref{fig:clinical_pipeline} gives a worked example.

\FloatBarrier
\subsection{Finding Schemas}
\label{app:clinical_schema}

\paragraph{X-ray.}
The chest X-ray schema covers the cardiovascular system, the mediastinum, the
pulmonary parenchyma, the airways, the pleura and the chest wall. Its findings
are cardiomegaly, aortic calcification, pulmonary-artery enlargement,
mediastinal widening, interstitial abnormalities, pulmonary opacities, masses,
nodules, bronchiectasis, emphysema, bronchial-wall thickening, pleural
effusion, pneumothorax and skeletal abnormalities. When reported, we also
extract location, laterality, size, border characteristics and calcification.

\paragraph{CT.}
The chest CT schema has seven sections: pulmonary parenchyma, pleura,
mediastinum, cardiovascular structures, thoracic skeleton and chest wall,
extrathoracic structures in the scan field, and diagnostic conclusion.
Parenchymal and pleural findings are recorded separately for the right and the
left side. Parenchymal findings are consolidation, ground-glass opacity,
tree-in-bud nodules, interstitial thickening, interlobular septal thickening,
fibrotic bands, solid nodules, calcified nodules, mass, bronchiectasis,
emphysema, bronchial-wall thickening and endobronchial fluid. Pleural findings
are pleural thickening, effusion, pneumothorax and pleural calcification.
Mediastinal findings are mediastinal mass and lymphadenopathy. Cardiovascular
findings are pericardial effusion, thrombus in the great vessels and arterial
calcification. Chest-wall findings are rib fracture and pectus deformity, and
the extrathoracic finding is an adrenal abnormality. With the side, these 25
findings give 42 finding labels. For each finding, we extract location, laterality, size,
thickness, border characteristics and calcification when stated, together with
the certainty of the statement. The diagnostic conclusion is extracted as a list
of diagnoses, each with its certainty.

\paragraph{MRI.}
The brain MRI schema has eleven categories: brain parenchyma, midline
structures, ventricular system, cisterns and sulci, meninges, pituitary gland,
optic nerves and chiasm, skull and soft tissue, intracranial vasculature,
paranasal sinuses, and overall impression. Parenchymal findings are acute
infarction, hemorrhage, white-matter lesions, mass-occupying lesions,
congenital malformations and cerebral atrophy. Ventricular findings cover size
and symmetry, cisternal and sulcal findings cover effacement and symmetry, and
sinus findings cover mucosal thickening. We extract location when reported, and
the Fazekas grade of white-matter lesions when stated. Each present finding
carries a certainty label (certain or uncertain). The impression is extracted as
a list of diagnoses, each with its own certainty label.

\paragraph{PET/CT.}
PET/CT reports describe individual lesions, so the PET/CT schema is a list of
lesions rather than a fixed set of findings. Extraction is restricted to lesions
of the lungs, mediastinum and pleura and to cervical and axillary lymph nodes,
which are the findings relevant to lung cancer staging. For each lesion, we
extract its size, shape, location, FDG uptake (SUVmax and whether uptake is
increased), invasion and metabolic stage. Shapes are mapped to 14 classes (e.g.,
lymph node, nodular opacity, ground-glass opacity, mass, consolidation, wall
thickening), locations to 6 classes (mediastinum, lung, abdomen, neck, axilla,
other), and uptake to two classes.

\FloatBarrier
\subsection{Matching and Scoring}
\label{app:clinical_scoring}

\paragraph{Matching.}
The schemas record findings, their locations and attributes, negation and
certainty. Each extracted report gives one label
per schema finding, with three values: present, absent when the report denies
the finding, and not mentioned. A hedged finding (\viet{\emph{theo dõi}}, \viet{\emph{nghĩ đến}},
\viet{\emph{chưa loại trừ}}) counts as present and keeps its certainty label. A
label is a true positive when both reports state the finding as present, a false
positive when the prediction asserts a finding that the reference denies or does
not mention, and a false negative when the prediction denies or omits a finding
that the reference asserts. Agreement on an absent finding is not a true
positive, so a model cannot score by denying every finding. Location enters the
label where the schema resolves it: for CT, the label is the pair of finding and
side, so a finding reported on the wrong side counts as one false positive and
one false negative. For PET/CT, predicted lesions are matched one-to-one to
reference lesions, and a pair matches when shape, location and FDG uptake class
agree and none of them is \emph{other}, so the lesion attributes enter the match.

\paragraph{Scores.}
Precision (P), Recall (R) and F1 follow from the true positive, false positive and false negative counts of each label. 
For X-ray, CT and MRI, the scores are macro-averaged over the finding labels. 
For PET/CT, they are computed per case over the matched lesions and averaged over studies.

\FloatBarrier
\revision{\subsection{Translated GREEN}\label{app:green}
Our models generate reports directly in Vietnamese, whereas GREEN~\cite{ostmeier2024green} is trained only on English reports, so we evaluate it in a translation-mediated setting. Every Vietnamese reference and generated report is translated into English independently by Qwen3-14B (greedy decoding, so a reference never sees its prediction), with a fixed radiology-translation prompt that preserves negations, laterality, anatomical segments, measurements and hedging wording. Each translated pair is then scored by the official GREEN-RadLlama2-7b judge, which counts matched findings $m$ and clinically significant errors $e$ (false or missing findings, wrong location or severity, extra or missing comparisons) and returns $\mathrm{GREEN}=m/(m+e)$. We use the official prompt, template and parser and run generation with vLLM; on 100 random pairs re-scored with the unmodified reference implementation, 98\% of scores are identical. Scores are averaged per system with 95\% patient-level cluster-bootstrap intervals. Table~\ref{tab:clinical} restricts GREEN to studies whose reference contains at least one abnormal finding (X-ray 271/1,055, CT 449/541, MRI 294/365, PET/CT 837/837). GREEN here therefore measures clinical agreement after translation and may be affected by translation errors; because all systems share the same references and the same translator, comparisons between systems remain like-for-like.}

\FloatBarrier
\subsection{Extraction Prompts}
\label{app:clinical_prompts}

The extraction prompts are written in Vietnamese. We show English translations,
shorten the schemas with ``[...]'', and translate schema keys, which are
Vietnamese identifiers in the actual prompts.

\begin{promptbox}{X-ray extraction prompt}
\scriptsize
\begin{verbatim}
[system] Extract information from the chest X-ray report into the JSON schema below.
Rules:
- Extract only information stated in the report; do not infer.
- If a field is not mentioned: value = null.
- Use "No" / "Normal" / "Not enlarged" only when the report explicitly states that
  the corresponding abnormality is absent.
- certainty: "Certain" if the report asserts it; "Uncertain" for suspected / possible /
  cannot be excluded / follow-up; null if the finding is not mentioned.
- For Location, Size and Border, copy the matching text from the report, else null.
- Follow_up is a list of {Disease, certainty}; [] if the report names no disease.
  Do not infer a disease from the findings if the report does not name it.
- Do not add, remove or rename keys. Return valid JSON only.
{
 "Cardiovascular": {
   "Cardiac_silhouette": {"status": "Enlarged | Not enlarged | null", "certainty": ...},
   "Aortic_knob": {"status": "Tortuous | Normal | null", "Calcification": "Yes | No | null",
                   "certainty": ...}, [...] },
 "Lung_parenchyma": {
   "Mass": {"status": "Yes | No | null", "Size": null, "Location": null,
            "Border": "Smooth | Irregular | Spiculated | Lobulated | null",
            "Calcification": ..., "Atelectasis": ..., "Bronchial_cutoff": ...,
            "certainty": ...}, [...] },
 "Pleura": {"Effusion": {"status": ..., "Side": "Left | Right | Bilateral | null", ...},
            "Pneumothorax": {...}},
 [...]
 "Impression": {"Abnormal": "Yes | No | null",
                "Follow_up": [{"Disease": "...", "certainty": "Certain | Uncertain"}]}
}
[user]  Chest X-ray report to extract: {report}
\end{verbatim}
\end{promptbox}

\begin{promptbox}{CT extraction prompt}
\scriptsize
\begin{verbatim}
[system] You are a radiologist. Task: extract information from a Vietnamese chest CT
report into the JSON schema below.
MANDATORY RULES:
1. Extract only what the report contains. Never infer or complete.
2. Do not add, remove or rename any key. Return every key of the schema.
3. status: "Yes" if the report asserts the finding; "No" only if the report negates
   that finding by its own name; null if the report says nothing about it.
   A negation applies only to the structure it names. Example:
   "Bronchial walls: not thickened, not dilated"
     -> Bronchial_wall_thickening = "No", Bronchiectasis = "No",
        Emphysema = null (the sentence is about the bronchi, not the alveoli).
   If unsure between "No" and null, choose null.
4. certainty: "Certain" if stated directly; "Uncertain" for suspected, follow-up,
   not excluded, possible, differential diagnosis; null if not mentioned.
5. Side: right -> Right, left -> Left; "both lungs" -> fill both sides identically;
   side unknown -> null on both sides.
6. Location, Size, Thickness, Station, Cobb angle, Haller index: copy the phrase
   verbatim (e.g. "S3-S5-S8", "d#36mm", "23x22mm"); do not convert units.
7. Unmentioned attributes -> null.
8. Term mapping (mandatory): all spellings of "emphysema" -> Emphysema; "GGO",
   "ground-glass" -> Ground_glass; "calcified nodule" -> Calcified_nodule (not
   Solid_nodule); "pleural fluid" -> Effusion on the stated side, never
   Pleural_thickening; [...]
9. Conclusion.Diagnoses: only from the IMPRESSION section, one item per diagnosis,
   verbatim. Do not derive diagnoses from the FINDINGS section.
10. Conclusion.Abnormal = "Yes" if Diagnoses is non-empty; "No" only if the
    impression states that no abnormality is seen.
11. Return valid JSON only.
JSON SCHEMA: {skeleton generated from the radiologist checklist}
[user]  Chest CT report to extract: {report}
\end{verbatim}
\end{promptbox}

\begin{promptbox}{MRI extraction prompt}
\scriptsize
\begin{verbatim}
[user]  You are a neuroradiologist. Below is an ontology of standardized findings for
brain MRI reports and a real report to extract.
ONTOLOGY (options separated by " | "): {ontology}
NOTE: Parenchyma.Space_occupying_lesion is only for intracranial lesions. Lesions of
the scalp or subcutaneous tissue go to Skull_soft_tissue.Scalp_lesion.
REPORT: """{report}"""
MANDATORY RULES:
1. For a field "A | B | ... | null", choose exactly one option. Never copy the string.
2. null means the report does not mention the field; "No" means the report explicitly
   rules it out. Never leave "..." and never guess.
3. Free-text fields (Location, Size, Type, Border): copy briefly from the report, or null.
4. Sequences_used: array of the sequences named in the report, or [].
5. If status is null, certainty is null. Otherwise certainty is "Certain" or
   "Uncertain" (suspected, possible, not excluded, follow-up).
6. Impression.Follow_up is a list of {Disease, certainty}; [] if no disease is named.
   Do not infer a disease name from the findings.
7. Return a single JSON with the ontology structure and no explanation.
\end{verbatim}
\end{promptbox}

\begin{promptbox}{PET/CT extraction prompt}
\scriptsize
\begin{verbatim}
[system] You extract structured information from PET/CT reports.
TASK: extract ALL lesions, lymph nodes, masses and imaging abnormalities related to
the lungs, mediastinum, pleura, cervical nodes, axillary nodes or the respiratory
system. Do not skip a lesion because its description is vague.
For EACH lesion, extract: 1. size  2. shape  3. location  4. FDG uptake
5. invasion  6. metabolic stage.
RULES: use only explicit information; do not infer, invent or add a diagnosis.
Missing information -> "None". A lesion that fits no class -> fallback class.
Never return [] if the report contains at least one lesion, node or abnormality.
Return a valid JSON list only.
{closed-set class definitions, with 2 examples per class}
OUTPUT FORMAT:
[{"Size": "...", "Shape": "...", "Location": "...",
  "FDG": {"SUVmax": "...", "Increased_uptake": "..."},
  "Invasion": "...", "Metabolic_stage": "..."}]
Example. Input: "Ground-glass nodule in the right upper lobe, 12 x 8 mm, mildly
increased FDG uptake (SUVmax: 2.8)."
Output: [{"Size": "12 x 8 mm", "Shape": "ground-glass", "Location": "lung",
          "FDG": {"SUVmax": "2.8", "Increased_uptake": "Yes"},
          "Invasion": "No invasion", "Metabolic_stage": "None"}]
[user]  {report}
\end{verbatim}
\end{promptbox}

\FloatBarrier

\clearpage
\section{Additional Experimental Results}
\label{app:results}

\newcommand{\ViMedCumulativeSection}{%
\FloatBarrier
\subsection{Cumulative Training on Report Generation and VQA}
\label{app:cumulative}
 
\revision{Table~\ref{tab:cumulative_delta} summarizes how each task changes as further tasks are added, and Table~\ref{tab:cumulative_by_modality} gives the per-modality scores behind Figure~\ref{fig:cumulative_eval} together with the zero-shot DeepSeek-v4.1 baseline, evaluated on the same test questions.
Each configuration is trained from the same initial checkpoint.
Acc.\ is the fraction of answers identical to the reference after lowercasing.}
 
\revision{\textbf{Effect of adding tasks.}
Table~\ref{tab:cumulative_delta} follows each task across the cumulative configurations with a metric suited to its output.
Adding tasks largely preserves earlier capabilities, with small degradations: averaged over modalities, report ROUGE-L decreases by 1.27 points and BERTScore by 0.14, VQA-Select accuracy by 1.17 (at most 2.24, on CT), and VQA-Respond ROUGE-L by 0.27 when VQA-Compose is added.
BLEU-4 is more sensitive: $-6.2$ on PET/CT reports when VQA-Respond is added and $-3.2$ on X-ray when VQA-Compose is added (Table~\ref{tab:cumulative_by_modality}).
VQA-Compose ROUGE-L is below VQA-Respond by 10.8, 5.0 and 6.3 points on X-ray, CT and MRI; PET/CT is the exception (75.7 against 71.7).}
 
\begin{table}[t]
  \centering
  \caption{\revision{Effect of adding training tasks. Each block follows one task, scored with the metric
  suited to its output: ROUGE-L and BERTScore for reports, exact-match accuracy for VQA-Select
  (single option letter), and ROUGE-L for the open-ended VQA tasks. All configurations start
  from the same checkpoint; R, S, P and C denote Report Generation, VQA-Select, VQA-Respond and
  VQA-Compose. $\Delta$ is the change from the first configuration that includes the task to
  R-S-P-C. Avg.\ is the unweighted mean over modalities. Full results for all metrics are
  given in Table~\ref{tab:cumulative_by_modality}.}}
  \label{tab:cumulative_delta}
  \small
  \setlength{\tabcolsep}{5pt}
  \begin{tabular}{@{}lll rrrr r@{}}
    \toprule
    \textbf{Task} & \textbf{Metric} & \textbf{Setup} & X-ray & CT & MRI & PET/CT & Avg. \\
    \midrule
    \multirow{4}{*}{Report} & \multirow{4}{*}{ROUGE-L} & R-S & 42.03 & 62.71 & 70.79 & 72.38 & 61.98 \\
     &  & R-S-P & 42.30 & 61.97 & 67.35 & 71.61 & 60.81 \\
     &  & R-S-P-C & 40.56 & 61.97 & 69.16 & 71.15 & 60.71 \\
    & & \textit{$\Delta$} & \textit{$-$1.47} & \textit{$-$0.74} & \textit{$-$1.63} & \textit{$-$1.23} & \textit{$-$1.27} \\
    \midrule
    \multirow{4}{*}{Report} & \multirow{4}{*}{\revision{BERT}} & R-S & 79.09 & 84.84 & 90.68 & 90.23 & 86.21 \\
     &  & R-S-P & 79.19 & 84.58 & 89.47 & 90.03 & 85.82 \\
     &  & R-S-P-C & 79.21 & 84.66 & 89.97 & 90.44 & 86.07 \\
    & & \textit{$\Delta$} & \textit{+0.12} & \textit{$-$0.18} & \textit{$-$0.71} & \textit{+0.21} & \textit{$-$0.14} \\
    \midrule
    \multirow{4}{*}{Select} & \multirow{4}{*}{Acc.} & R-S & 95.70 & 85.40 & 92.82 & 94.85 & 92.19 \\
     &  & R-S-P & 95.50 & 85.26 & 93.37 & 91.75 & 91.47 \\
     &  & R-S-P-C & 95.50 & 83.16 & 92.66 & 92.78 & 91.03 \\
    & & \textit{$\Delta$} & \textit{$-$0.20} & \textit{$-$2.24} & \textit{$-$0.16} & \textit{$-$2.07} & \textit{$-$1.17} \\
    \midrule
    \multirow{3}{*}{Respond} & \multirow{3}{*}{ROUGE-L} & R-S-P & 68.93 & 66.20 & 60.40 & 72.73 & 67.06 \\
     &  & R-S-P-C & 68.41 & 65.95 & 61.18 & 71.66 & 66.80 \\
    & & \textit{$\Delta$} & \textit{$-$0.52} & \textit{$-$0.25} & \textit{+0.78} & \textit{$-$1.07} & \textit{$-$0.27} \\
    \midrule
    \multirow{1}{*}{Compose} & \multirow{1}{*}{ROUGE-L} & R-S-P-C & 57.64 & 60.98 & 54.90 & 75.68 & 62.30 \\
    \bottomrule
  \end{tabular}
\end{table}
 
\revision{\textbf{VQA-Select.}
For \revision{DeepSeek-v4.1}, R-S-P and R-S-P-C, the answer is one option letter, so ROUGE-1, ROUGE-L and Acc.\ coincide; R-S was trained to answer with the letter and the option text, which raises its lexical scores.
BLEU-4 and BERTScore are not informative here (\revision{DeepSeek-v4.1}: BLEU-4 87.48 on CT at 58.82\% accuracy), so we compare Acc.\ only.
\revision{DeepSeek-v4.1} already answers 85.2\% of the X-ray and 81.4\% of the PET/CT questions; R-S adds 10.5 and 13.4 points on these modalities and 26.6 and 26.8 points on CT and MRI.
From R-S to R-S-P-C, Acc.\ changes by at most 2.2 points (CT).}
 
\revision{\textbf{Open-ended tasks.}
With all four tasks, our model exceeds \revision{DeepSeek-v4.1} in ROUGE-L by 26.0 to 55.4 points on report generation, 33.2 to 47.6 on VQA-Respond and 28.3 to 49.5 on VQA-Compose.
It reproduces the reference answer verbatim for 12.2\% to 33.6\% of the open-ended questions, mostly short templated answers (view, body region or a negation; on CT VQA-Compose, ``No.'' accounts for 361 of the 455 exact matches), against at most 0.6\% for \revision{DeepSeek-v4.1}.
The clinical gap is much smaller than the lexical gap on CT and MRI (Appendix~G.3).}
 
\begin{table*}[t]
  \centering
  \caption{Zero-shot \revision{DeepSeek-v4.1} baseline and our framework across cumulative training stages.
  R, S, P and C denote Report Generation, VQA-Select, VQA-Respond and VQA-Compose. All scores
  are on a scale from 0 to 100. Acc.\ is the fraction of questions answered exactly as the
  reference (case-insensitive) and is reported only for VQA-Select. \revision{-- (not applicable)} marks
  Acc.\ for Report Generation, VQA-Respond and VQA-Compose: these tasks produce free-form text,
  for which exact match is either undefined (reports) or too strict to be informative
  (open-ended answers). VQA-Select answers are single option letters, so ROUGE equals Acc.,
  except in R-S, where answers also contain the option text.}
  \label{tab:cumulative_by_modality}
  \setlength{\tabcolsep}{2.5pt}
  \resizebox{\textwidth}{!}{%
  \begin{tabular}{@{}lll *{20}{r}@{}}
    \toprule
    & & & \multicolumn{4}{c}{\textbf{BLEU-4}} & \multicolumn{4}{c}{\textbf{ROUGE-1}}
        & \multicolumn{4}{c}{\textbf{ROUGE-L}} & \multicolumn{4}{c}{\revision{\textbf{BERT}}}
        & \multicolumn{4}{c}{\textbf{Acc.}} \\
    \cmidrule(lr){4-7}\cmidrule(lr){8-11}\cmidrule(lr){12-15}\cmidrule(lr){16-19}\cmidrule(lr){20-23}
    \textbf{Method} & \textbf{Setup} & \textbf{Task} & X-ray & CT & MRI & \revision{PET/CT} & X-ray & CT & MRI & \revision{PET/CT} & X-ray & CT & MRI & \revision{PET/CT} & X-ray & CT & MRI & \revision{PET/CT} & X-ray & CT & MRI & \revision{PET/CT} \\
    \midrule
    \multirow{4}{*}{\revision{DeepSeek-v4.1}} & \multirow{4}{*}{Zero-shot} & Report & 4.48 & 9.91 & 7.61 & 2.20 & 19.99 & 40.74 & 36.71 & 26.15 & 14.53 & 22.58 & 20.36 & 15.72 & 69.57 & 72.43 & 72.55 & 70.77 & \revision{--} & \revision{--} & \revision{--} & \revision{--} \\
     &  & Select & 96.01 & 87.48 & 90.07 & 95.00 & 85.21 & 58.82 & 66.03 & 81.44 & 85.21 & 58.82 & 66.03 & 81.44 & 98.39 & 95.60 & 96.39 & 98.01 & 85.21 & 58.82 & 66.03 & 81.44 \\
     &  & Respond & 7.91 & 7.24 & 9.14 & 5.32 & 28.37 & 27.00 & 32.37 & 31.70 & 24.04 & 23.96 & 27.98 & 24.09 & 75.65 & 77.56 & 75.46 & 76.73 & \revision{--} & \revision{--} & \revision{--} & \revision{--} \\
     &  & Compose & 8.61 & 10.80 & 7.68 & 8.82 & 32.59 & 31.89 & 29.87 & 31.86 & 27.94 & 30.50 & 26.64 & 26.16 & 77.43 & 74.59 & 74.84 & 76.09 & \revision{--} & \revision{--} & \revision{--} & \revision{--} \\
    \midrule
    \multirow{9}{*}{Ours} & \multirow{2}{*}{R-S} & Report & 13.46 & 42.95 & 53.85 & 55.47 & 46.99 & 65.87 & 73.11 & 75.64 & 42.03 & 62.71 & 70.79 & 72.38 & 79.09 & 84.84 & 90.68 & 90.23 & \revision{--} & \revision{--} & \revision{--} & \revision{--} \\
     &  & Select & 96.16 & 90.92 & 94.67 & 94.63 & 96.25 & 91.03 & 94.46 & 97.35 & 96.25 & 90.89 & 94.44 & 97.25 & 99.26 & 98.39 & 98.66 & 99.17 & 95.70 & 85.40 & 92.82 & 94.85 \\
    \cmidrule(l){2-23}
     & \multirow{3}{*}{R-S-P} & Report & 13.84 & 42.17 & 54.44 & 49.23 & 47.52 & 64.81 & 71.31 & 73.96 & 42.30 & 61.97 & 67.35 & 71.61 & 79.19 & 84.58 & 89.47 & 90.03 & \revision{--} & \revision{--} & \revision{--} & \revision{--} \\
     &  & Select & 98.85 & 96.09 & 98.30 & 97.87 & 95.50 & 85.26 & 93.37 & 91.75 & 95.50 & 85.26 & 93.37 & 91.75 & 99.54 & 98.48 & 99.31 & 99.14 & 95.50 & 85.26 & 93.37 & 91.75 \\
     &  & Respond & 56.04 & 42.57 & 48.99 & 49.57 & 76.34 & 67.90 & 63.05 & 78.04 & 68.93 & 66.20 & 60.40 & 72.73 & 90.10 & 89.25 & 87.05 & 91.77 & \revision{--} & \revision{--} & \revision{--} & \revision{--} \\
    \cmidrule(l){2-23}
     & \multirow{4}{*}{R-S-P-C} & Report & 10.64 & 42.11 & 52.98 & 49.40 & 44.96 & 65.49 & 71.77 & 75.54 & 40.56 & 61.97 & 69.16 & 71.15 & 79.21 & 84.66 & 89.97 & 90.44 & \revision{--} & \revision{--} & \revision{--} & \revision{--} \\
     &  & Select & 98.85 & 95.50 & 98.11 & 98.14 & 95.50 & 83.16 & 92.66 & 92.78 & 95.50 & 83.16 & 92.66 & 92.78 & 99.54 & 98.26 & 99.24 & 99.22 & 95.50 & 83.16 & 92.66 & 92.78 \\
     &  & Respond & 55.19 & 41.81 & 50.57 & 45.43 & 76.11 & 67.71 & 63.58 & 76.71 & 68.41 & 65.95 & 61.18 & 71.66 & 89.95 & 88.78 & 87.29 & 91.53 & \revision{--} & \revision{--} & \revision{--} & \revision{--} \\
     &  & Compose & 30.64 & 27.77 & 33.57 & 53.84 & 62.06 & 61.57 & 55.69 & 78.71 & 57.64 & 60.98 & 54.90 & 75.68 & 86.69 & 84.84 & 83.45 & 92.00 & \revision{--} & \revision{--} & \revision{--} & \revision{--} \\
    \bottomrule
  \end{tabular}}
\end{table*}
}

\FloatBarrier
\subsection{Full Report-Generation Metrics}
\label{app:full_metrics}
\revision{Table~\ref{tab:full-text} reports all text-similarity metrics for every model of Table~\ref{tab:inhouse_all}, with ROUGE-1 and 95\% patient-level bootstrap intervals for BERT.}

\begin{table}[!htbp]
\centering
\caption{\revision{
Text-similarity metrics on the ViMed-Rad test set
($\times 100$) for all models in
Table~\ref{tab:inhouse_all}.
B-4: BLEU-4; R-L: ROUGE-L; BERT: BERTScore.
CI: 95\% patient-level bootstrap interval
of BERT ($B=2{,}000$).
Bold and underline indicate the best and
second-best results per modality and metric.
-- denotes unavailable results.
}}
\label{tab:full-text}

\begingroup
\scriptsize
\setlength{\tabcolsep}{3.5pt}
\renewcommand{\arraystretch}{1.08}

\begin{minipage}[t]{0.49\textwidth}
\centering
\resizebox{\linewidth}{!}{%
\begin{tabular}{@{}lrrrl@{}}
\toprule
\textbf{Model} & \textbf{B-4} &
\textbf{R-L} & \textbf{BERT} &
\textbf{BERT 95\% CI} \\
\midrule
\multicolumn{5}{@{}l}{\textbf{X-ray}} \\
\midrule
RadFM & 0.02 & 0.18 & 12.21 & -- \\
LLaVA-Med & 2.53 & 23.62 & 56.28 & -- \\
M3D & -- & -- & -- & -- \\
MedVersa & 2.22 & 26.00 & 57.30 & -- \\
MedGemma 1.5 & 0.39 & 9.19 & 50.34 & -- \\
GPT-4o & 2.26 & 23.50 & 55.85 & -- \\
\cmidrule(lr){1-5}
Single &
\underline{14.50} &
\textbf{41.08} &
\underline{78.72} &
[78.24, 79.23] \\
Joint-I &
10.64 &
\underline{40.56} &
\textbf{79.21} &
[78.69, 79.72] \\
Joint-F &
\textbf{16.62} &
39.89 &
78.18 &
[77.74, 78.63] \\
\midrule
\multicolumn{5}{@{}l}{\textbf{CT}} \\
\midrule
RadFM & 0.43 & 5.83 & 56.73 & -- \\
LLaVA-Med & 4.04 & 22.41 & 64.16 & -- \\
M3D & 3.41 & 33.05 & 66.98 & -- \\
MedVersa & 0.01 & 0.36 & 55.54 & -- \\
MedGemma 1.5 & 5.64 & 35.89 & 70.93 & -- \\
GPT-4o & 1.88 & 26.69 & 66.29 & -- \\
\cmidrule(lr){1-5}
Single &
\underline{43.75} &
\underline{63.02} &
\underline{84.89} &
[84.39, 85.40] \\
Joint-I &
42.11 &
61.97 &
84.66 &
[84.12, 85.19] \\
Joint-F &
\textbf{46.06} &
\textbf{63.56} &
\textbf{85.07} &
[84.58, 85.56] \\
\bottomrule
\end{tabular}%
}
\end{minipage}
\hfill
\begin{minipage}[t]{0.49\textwidth}
\centering
\resizebox{\linewidth}{!}{%
\begin{tabular}{@{}lrrrl@{}}
\toprule
\textbf{Model} & \textbf{B-4} &
\textbf{R-L} & \textbf{BERT} &
\textbf{BERT 95\% CI} \\
\midrule
\multicolumn{5}{@{}l}{\textbf{MRI}} \\
\midrule
RadFM & 0.11 & 1.69 & 57.26 & -- \\
LLaVA-Med & 0.05 & 3.57 & 59.20 & -- \\
M3D & -- & -- & -- & -- \\
MedVersa & 0.01 & 0.26 & 53.27 & -- \\
MedGemma 1.5 & 2.19 & 14.30 & 68.65 & -- \\
GPT-4o & 29.66 & 39.00 & 76.88 & -- \\
\cmidrule(lr){1-5}
Single &
\textbf{53.91} &
65.49 &
89.55 &
[88.82, 90.29] \\
Joint-I &
\underline{52.98} &
\underline{69.16} &
\underline{89.97} &
[89.31, 90.61] \\
Joint-F &
52.96 &
\textbf{69.30} &
\textbf{90.10} &
[89.37, 90.80] \\
\midrule
\multicolumn{5}{@{}l}{\textbf{PET/CT}} \\
\midrule
RadFM & 0.06 & 28.33 & 69.49 & -- \\
LLaVA-Med & 0.01 & 27.89 & 64.63 & -- \\
M3D & 0.04 & 23.53 & 67.21 & -- \\
MedVersa & 0.01 & 0.24 & 56.98 & -- \\
MedGemma 1.5 & 1.38 & 15.03 & 63.53 & -- \\
GPT-4o & 31.12 & 52.76 & 81.09 & -- \\
\cmidrule(lr){1-5}
Single &
\underline{52.24} &
\textbf{72.16} &
\textbf{90.73} &
[90.38, 91.08] \\
Joint-I &
49.40 &
\underline{71.15} &
\underline{90.44} &
[90.08, 90.79] \\
Joint-F &
\textbf{53.30} &
70.96 &
90.14 &
[89.75, 90.54] \\
\bottomrule
\end{tabular}%
}
\end{minipage}

\endgroup
\end{table}

\FloatBarrier
\subsection{\revision{Joint versus Single-Modality Training}}
\label{app:joint_single}
\revision{Pairing CT with MRI also improves MRI GREEN from
62.24 to 65.17, with a paired gain of 2.9 points
(95\% CI: [0.9, 4.9]), while reducing false findings per
report from 0.81 to 0.68. Together with Table~\ref{tab:clinical_modality_combinations},
these results indicate that cross-modal benefits depend on
both modality composition and the evaluation metric.}
\ViMedTableJoint

\FloatBarrier
\subsection{\revision{Clinical Metrics}}
\label{app:clinical_zeroshot}

\revision{Table~\ref{tab:clinical} reports clinical P, R, F1 and GREEN for GPT-4o, DeepSeek-v4.1 and our three variants.}
On CT and MRI, \revision{DeepSeek-v4.1} is within 1.2 F1 points
of both joint models: 47.83 on CT against 46.74 for Joint-I and 47.69 for Joint-F,
and 43.84 on MRI against 44.95 and 44.98. It is 5.6 to 7.3 points below them on
X-ray and 37.4 to 38.8 points below on PET/CT. Single gives the best F1 on X-ray,
CT and MRI, and Joint-I on PET/CT.

\begin{table}[th]
\centering\small
\begin{threeparttable}
\caption{\revision{Clinical metrics on the ViMed-Rad test set ($\times$100). P, R and F1 are macro-averaged over finding labels; GREEN is computed on studies with abnormal findings, with 95\% patient-level bootstrap intervals. Bold: best; underline: second best, per modality and metric.}}
\label{tab:clinical}
\begin{tabular}{ll rrr r l}
\toprule
Modality & Model & P & R & F1 & GREEN & GREEN 95\% CI \\
\midrule
X-ray & GPT-4o & 44.81 & 45.17 & 43.65 & 30.6 & [25.8, 35.9] \\
 & DeepSeek-v4.1 & 46.03 & 42.41 & 40.81 & 47.9 & [42.8, 53.4] \\
\cmidrule(l){2-7}
 & Single & \textbf{48.66} & \textbf{49.74} & \textbf{48.82} & 49.7 & [45.3, 54.6] \\
 & Joint-I & 46.04 & 46.83 & 46.42 & \textbf{51.0} & [46.5, 55.7] \\
 & Joint-F & \underline{48.05} & \underline{48.45} & \underline{48.13} & \underline{49.8} & [45.1, 54.6] \\
\midrule
CT & GPT-4o & 45.95 & 49.27 & 46.77 & 8.6 & [7.3, 9.9] \\
 & DeepSeek-v4.1 & \underline{48.21} & 49.95 & \underline{47.83} & 23.2 & [21.3, 25.3] \\
\cmidrule(l){2-7}
 & Single & \textbf{51.03} & \textbf{50.79} & \textbf{48.86} & 37.5 & [35.6, 39.5] \\
 & Joint-I & 46.31 & 49.86 & 46.74 & \underline{39.1} & [37.1, 40.9] \\
 & Joint-F & 46.65 & \underline{50.01} & 47.69 & \textbf{40.6} & [38.7, 42.5] \\
\midrule
MRI & GPT-4o & 43.55 & 43.97 & 42.74 & 16.9 & [15.1, 18.9] \\
 & DeepSeek-v4.1 & 45.36 & 44.85 & 43.84 & 29.8 & [27.4, 32.2] \\
\cmidrule(l){2-7}
 & Single & \textbf{50.72} & \textbf{49.55} & \textbf{48.67} & \textbf{57.3} & [54.6, 60.0] \\
 & Joint-I & 46.09 & 46.92 & 44.95 & \underline{52.4} & [49.8, 55.0] \\
 & Joint-F & \underline{48.87} & \underline{47.44} & \underline{44.98} & 51.8 & [49.3, 54.5] \\
\midrule
PET/CT\tnote{\dag} & GPT-4o & 10.08 & 5.90 & 6.97 & 8.7 & [7.9, 9.5] \\
 & DeepSeek-v4.1 & 26.83 & 18.20 & 20.16 & 6.5 & [5.7, 7.3] \\
\cmidrule(l){2-7}
 & Single & \underline{68.80} & \textbf{56.24} & \underline{58.63} & \underline{58.6} & [57.0, 60.1] \\
 & Joint-I & \textbf{79.47} & 52.20 & \textbf{58.95} & \textbf{62.0} & [60.3, 63.6] \\
 & Joint-F & 67.99 & \underline{55.46} & 57.59 & 58.4 & [56.7, 60.1] \\
\bottomrule
\end{tabular}
\begin{tablenotes}\footnotesize
\item[\dag] PET/CT P, R and F1 are computed per case over matched lesions and averaged over cases.
\end{tablenotes}
\end{threeparttable}
\end{table}

\FloatBarrier
\subsection{\revision{Translate-then-Evaluate Baselines}}
\label{app:translate_evaluate}
\revision{Table~\ref{tab:baseline_deepseek_combined} scores the English outputs of the medical VLMs after translation into Vietnamese with an LLM or with NLLB-200. This scores higher than generating Vietnamese directly (Table~\ref{tab:inhouse_all}) for most models and benchmarks.}
\ViMedTableTranslated

\FloatBarrier
\ViMedCumulativeSection